\documentclass[11pt]{article}
\usepackage{quietbrand}
\usepackage[numbers,sort&compress]{natbib}
\usepackage{subcaption,colortbl,float,url,tikz,xspace}
\usepackage[shortlabels,inline]{enumitem}
\usepackage[capitalize]{cleveref}
\usetikzlibrary{arrows.meta,decorations.pathreplacing,positioning}
\usepackage{amsmath,amsfonts,bm}

\def\eqref#1{equation~\ref{#1}}

\def\1{\bm{1}}

\DeclareMathAlphabet{\mathsfit}{\encodingdefault}{\sfdefault}{m}{sl}
\SetMathAlphabet{\mathsfit}{bold}{\encodingdefault}{\sfdefault}{bx}{n}

\PaperSetup{brand={PHILO AI},brandcolor={22189C},abstractbackground=true,abstractframe=false,projectlinks=false,herofigure=true}
\title{What to Cache for Consistent Autoregressive Video Generation}
\author{\PaperAuthor{Yishan Huang}{1,2}\PaperAuthorSep
\PaperAuthor{Xiaoxi Liang}{1}\PaperAuthorSep
\PaperAuthor{Haonan An}{3}\PaperAuthorSep
\PaperAuthor{Jiasheng Zhang}{1}\PaperAuthorSep
\PaperAuthor{Renlong Chen}{1}}
\date{}
\PaperAffiliation{\textsuperscript{1}Philo AI\quad
\textsuperscript{2}University of Hong Kong\quad
\textsuperscript{3}City University of Hong Kong}
\PaperLogo{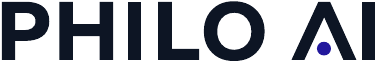}
\PaperFigure{\includegraphics[width=459.0bp]{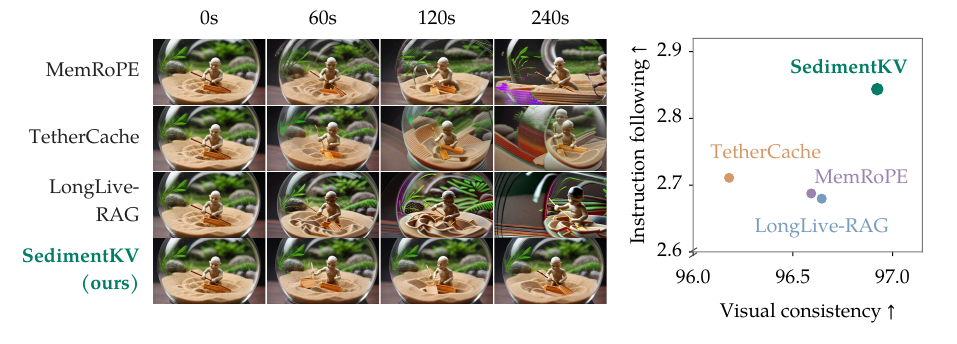}}{\textbf{SedimentKV improves long-horizon visual consistency and instruction following.} Left: a 240s example. Right: 128 prompts at 240s. Visual consistency: mean official VBench-Long subject/background consistency ($\times100$). Instruction following: WorldModelBench (0--3). Higher is better.}{fig:sedimentkv-teaser}
\newsavebox{\ArxivTableBox}
\newcommand{\FitTable}[1]{%
  \begingroup
  \setlength{\tabcolsep}{2.3pt}%
  \sbox{\ArxivTableBox}{#1}%
  \ifdim\wd\ArxivTableBox>\linewidth
    \resizebox{\linewidth}{!}{\usebox{\ArxivTableBox}}%
  \else
    \usebox{\ArxivTableBox}%
  \fi
  \endgroup
}
\makeatletter
\patchcmd{\PaperMakeFrontmatter}{\vspace{19pt}}{\vspace{9pt}}{}{}
\makeatother
\begin{document}
\PaperMakeFrontmatter{\normalsize In autoregressive video generation, the historical key-value (KV) cache is crucial for long-term visual consistency, yet GPU memory and real-time constraints require it to remain bounded. Between the initial sink and recent window lies middle KV, which spans most of the history during long rollouts yet remains poorly understood, and is typically discarded or selected using online attention or similarity. Through extensive empirical analysis across diverse video generation backbones, we establish that retaining middle KV causally improves long-range consistency and reveal two key findings. (1) Attention to middle KV is broadly distributed rather than concentrated on specific historical frames or prompt-transition boundaries. (2) Middle KV serves as a continuous visual reference whose cached errors also propagate to later frames, so selecting history by similarity to the latest generated state risks reinforcing accumulated visual drift. Based on these findings, we propose SedimentKV, a training-free, content-agnostic KV-cache policy. SedimentKV maintains a bounded KV cache online during unknown-length video rollouts, preserving broad coverage of middle history while favoring earlier visual references with less accumulated drift. Extensive image-to-video and text-to-video evaluations up to 240 seconds across diverse backbones show that SedimentKV consistently improves long-horizon visual consistency while preserving visual quality, motion smoothness, and instruction following.
}
\section{Introduction}
\label{sec:introduction}

Recent advances in autoregressive video generation have made real-time streaming increasingly feasible, enabling interactive long-horizon applications such as controllable visual worlds and game-like simulations \citep{causvid2025,selfforcing2025,longlive2026,rollingforcing2026}. In autoregressive rollout, the historical key-value (KV) cache plays a critical role in maintaining long-term visual consistency, including subject identity, appearance, scene layout, and motion continuity. However, retaining the full history causes the KV cache to grow continuously with the rollout, leading to increasing memory and computational overhead. In practice, GPU memory constraints and real-time inference requirements therefore necessitate a bounded KV cache.

Existing bounded-cache strategies typically retain history through a recent sliding window or a sink-plus-recent layout \citep{selfforcing2025,longlive2026,rollingforcing2026}, or select states based on attention or similarity signals \citep{deepforcing2026,bife2025,longliverag2026}. While effective at bounding the active cache, these designs offer limited insight into how different parts of the cache contribute to generation. Recent work retains selected intermediate history alongside sink and recent context \citep{deepforcing2026,contextforcing2026}, motivating the sink, middle, and recent decomposition used here. The roles of the two boundaries are well established: sink KV provides a persistent anchor, while recent KV supports short-term continuity \citep{longlive2026,rollingforcing2026}. By contrast, the functional role of the middle region remains less systematically understood despite spanning most of the history during long rollouts and carrying rich long-range visual context. Understanding its role is therefore critical for principled KV-cache design.

To this end, we systematically study middle KV across diverse autoregressive video backbones. We first establish that retaining middle KV causally improves long-range visual consistency. We then examine how middle KV is read by attention and how it shapes subsequent generation, asking whether online attention or similarity signals reliably guide retention: \textbf{(1) Attention to middle KV is broadly distributed rather than concentrated on specific historical frames, prompt-transition boundaries, or matched past actions.} Attention weights depend primarily on temporal position, while high-attention frames shift rapidly over time. Moreover, retaining high-attention frames provides no clear next-chunk identity benefit over random selection. \textbf{(2) Middle KV primarily serves as a continuous visual reference for subsequent generation.} Repeating a prompted action does not require direct access to the earlier action KV. Middle KV also shapes subsequent visual appearance and scene structure: perturbing cached identity or spatial layout propagates to later frames. Consequently, as generation errors accumulate, selecting history by similarity to the latest generated state risks bringing drifted frames back into the cache.

Based on these findings, we further propose SedimentKV, a training-free, content-agnostic KV-cache policy for autoregressive video generation. SedimentKV maintains a bounded middle reservoir online over unknown-length streams, allowing candidates throughout the history to participate in retention without deterministic temporal blind spots, while a time-weighted survival rule biases retention toward earlier visual references with less accumulated drift. Extensive image-to-video and text-to-video evaluations up to 240 seconds across diverse backbones show that SedimentKV consistently improves long-horizon visual consistency while preserving visual quality, motion smoothness, and instruction following. These results support the practical value of the two design principles derived from our analysis: broad historical coverage and preferential retention of earlier visual references.

In summary, our contributions are:
\begin{itemize}
\item We systematically study middle KV across diverse autoregressive video backbones, establishing that retaining middle KV causally improves long-range consistency. We further show that attention to middle KV is broadly distributed and primarily follows temporal position while cached states shape future appearance, revealing why online attention scores and similarity to the latest generated state offer limited guidance for middle KV retention.
\item We propose SedimentKV, a training-free, content-agnostic KV-cache policy that maintains broad coverage of middle history online over unknown-length streams while using a time-weighted survival rule to preferentially preserve earlier visual references with less accumulated drift.
\item Extensive image-to-video and text-to-video evaluations up to 240 seconds across diverse backbones demonstrate improved long-horizon visual consistency while maintaining visual quality, motion smoothness, and instruction following.
\end{itemize}

\section{Background and related work}
\label{sec:related-work}

\textbf{Autoregressive video generation.}
CausVid distills video diffusion into a few-step causal generator, while Self
Forcing trains on the model's own rollouts to reduce exposure
bias~\citep{causvid2025,selfforcing2025}. LongLive and Rolling Forcing extend
streaming generation through long-video training and rolling-window
denoising, respectively~\citep{longlive2026,rollingforcing2026}.
Ca2-VDM shares caches across denoising steps, and Quant VideoGen reduces KV
precision~\citep{ca2vdm2025,quantvideogen2026}. LoL and Infinity-RoPE address
positional handling in extended rollouts~\citep{lol2026,infinityrope2026}.
These advances enable efficient streaming, while error accumulation remains
a challenge for long-horizon consistency~\citep{wang2026errorarvdm}.

\textbf{KV cache partitioning.}
StreamingLLM retains initial attention sinks alongside a recent window in
language models~\citep{streamingllm2024}. In video generation, initial anchors
and recent context support global stability and local
continuity~\citep{longlive2026,rollingforcing2026}; our Sink+FIFO baseline
follows this layout. Intermediate history introduces an additional memory
region: Context Forcing separates sink, slow, and fast
memory~\citep{contextforcing2026}, Relax Forcing uses sink, history, and
tail~\citep{relaxforcing2026}, and TetherCache uses sink, memory, and
recent regions~\citep{tethercache2026}. PackForcing uses sink, middle, and
recent regions, with learned spatiotemporal compression of middle
history~\citep{packforcing2026}. PackCache preserves conditioning
anchors and allocates frame budgets by temporal
distance~\citep{packcache2026}. In this work, we distinguish sink, middle,
and recent KV to study the functional role of intermediate history.

\textbf{Historical KV selection.}
Within a cache layout, retention policies determine which history survives.
LongLive combines a persistent frame sink with a sliding recent window
\citep{longlive2026}, a retention pattern represented by our Sink+FIFO baseline.
Other approaches select or retrieve history using attention or content signals.
For language models, H$_2$O and TOVA use attention-based
eviction~\citep{h2o2023,tova2024}, Scissorhands exploits persistent token
importance~\citep{scissorhands2023}, and SnapKV selects head-specific prompt
positions~\citep{snapkv2024}. For video, Deep Forcing retains tokens
participating in recent attention~\citep{deepforcing2026}, Context Forcing
consolidates tokens with low temporal key similarity~\citep{contextforcing2026}, and Relax Forcing balances
anchor alignment against recent-context redundancy~\citep{relaxforcing2026}.
LongLive-RAG uses a learned embedding of the latest completed latent to retrieve
historical entries by cosine similarity, excluding recent entries, and
incorporates the retrieved context into the active KV cache
\citep{longliverag2026}. WorldKV retrieves chunks by camera/action
correspondence and prunes redundant tokens~\citep{worldkv2026}.
Beyond selection, MemRoPE aggregates past keys and values into long- and short-term
moving-average memory tokens with online RoPE~\citep{memrope2026}, while
TetherCache combines attention-diversity gated recall with statistical
alignment of recalled memory~\citep{tethercache2026}.
Our study examines how attention and similarity signals relate to the value
of retained visual references. These findings motivate SedimentKV, which combines
reservoir sampling~\citep{vitter1985random,efraimidis2006weighted} with an
early-time retention preference, without content-dependent scoring.

\section{A systematic study of middle KV}
\label{sec:mechanism-evidence}

We study the causal contribution, attention distribution, and visual influence of middle KV between the initial sink and recent window.

Facial identity is sensitive to accumulated visual drift, making it a useful readout of long-horizon consistency. Face localization and ArcFace similarity~\citep{deng2019arcface} provide a direct measure of identity preservation, which we use as the main readout in our mechanism studies.
We construct the long-horizon test suites from single-human I2V cases in VBench-I2V~\citep{huang2025vbenchpp} with a clear target face.
Our long-horizon analyses use two test suites: a fixed-prompt (\emph{no-switch}) suite and a multi-action (\emph{prompt-switch}) suite whose instructions change over time. Separate four-stage action sequences with generated neutral I2V references or native T2V inputs support the sequential-prompt probes.
Appendix~\ref{app:input-suites} details the input construction, and
Appendix~\ref{app:metrics} defines the metrics used in the main figures.

We assess the cross-backbone generality of these findings on four representative
autoregressive video systems: a causal streaming adaptation of
daVinci-MagiHuman~\citep{davincimagihuman2026},
Wan2.1~\citep{wan2025}, Wan2.2 with LongLive-2.0~\citep{longlive22026}, and
HY-World 1.5~\citep{hunyuanvideo15_2025,worldplay2025}.
Appendix~\ref{app:four-backbones} describes the
corresponding platforms,
execution paths, and backbone-local KV budget definitions. Across all models,
cache interventions are executed at the granularity of latent-frame KV slots.
The action-sequence probes additionally use native Self-Forcing DMD T2V,
reported separately from the main I2V configurations.

\subsection{Retaining middle KV causally improves long-range consistency}
\label{sec:core-middle-visibility}

\begin{figure}[!htbp]
  \centering
  \includegraphics[width=400.0bp]{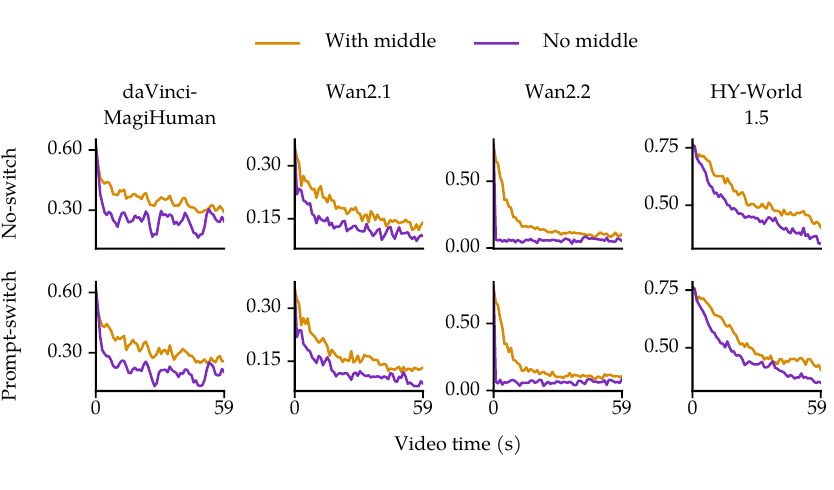}
  \caption{\textbf{Retaining middle KV improves identity consistency.}
  ArcFace similarity over 60s with middle KV visible (orange) or masked
  (purple), holding sink and recent KV fixed. Columns show backbones; top/bottom
  rows show no-switch/prompt-switch suites. Curves average valid target-face
  measurements across 39 cases. Paired differences and 95\% intervals:
  Appendix~\ref{app:middle-visibility-uncertainty}.}
  \label{fig:core-middle-visibility-facesim-60s}
\end{figure}

\textbf{Retaining middle KV improves long-range consistency.}
We first ask whether middle KV has a causal effect once the sink and recent
window are fixed. Under matched prompts and generation seeds, we compare a
no-middle setting that hides the middle region with a with-middle setting that
restores it (Figure~\ref{fig:core-middle-visibility-facesim-60s}).

As shown in Figure~\ref{fig:core-middle-visibility-facesim-60s}, restoring
middle KV visibility increases identity similarity across all four
backbones over the first 60 seconds. The 95\% paired-bootstrap confidence
interval for the 0--60s mean difference remains above zero for every backbone
on both test suites. Retaining middle KV thus causally improves long-range visual consistency beyond what sink and recent KV alone provide.

Having established the causal value of middle KV, we next examine how attention
is distributed across this history.
\begin{figure}[!htbp]
  \centering
  \includegraphics[width=459.0bp]{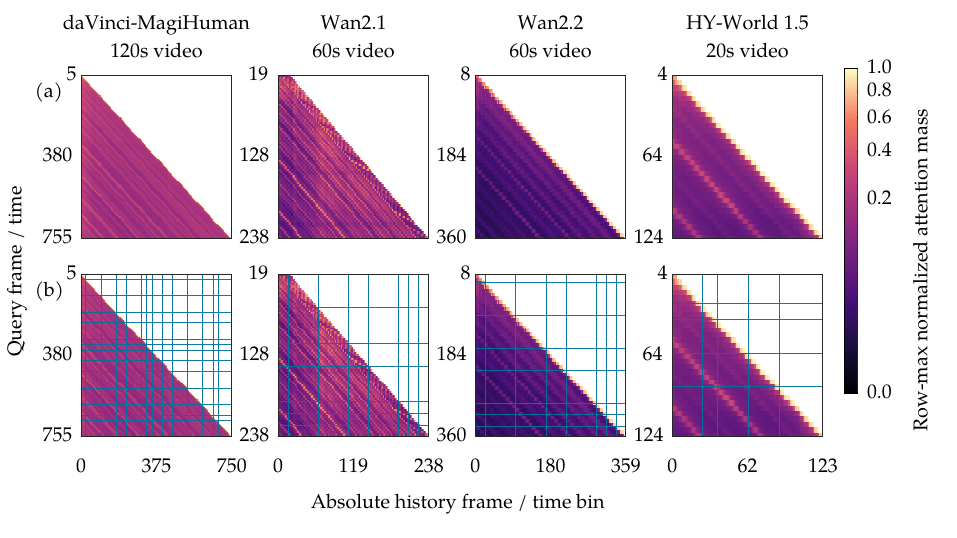}
  \caption{\textbf{Attention to middle KV spans broad temporal regions.}
  Heatmaps average attention over model components and cases on the
  (a) no-switch and (b) prompt-switch suites. Horizontal/vertical axes index
  historical/query positions. Each row is normalized by its maximum attention
  mass; cyan lines mark prompt switches. Both settings show broad temporal
  bands.}
  \label{fig:layer-temporal-atlas}
  \label{fig:layer-temporal-promptswitch-sharedschedule}
\end{figure}

\subsection{Attention to middle KV is broadly distributed}
\label{sec:distributed-middle-history-readout}

\textbf{Attention to middle KV is broadly distributed rather than concentrated on a few frames or prompt-transition boundaries.}
In Figure~\ref{fig:layer-temporal-atlas}, concentrating on a few specific historical frames would appear as bright vertical lines at fixed history indices; instead, attention in both test suites is broadly distributed across middle history, with no vertical concentration even at prompt-switch boundaries (shared-schedule protocol in Appendix~\ref{app:input-promptswitch}). Single-case, layer-, and head-level readouts confirm the same broad distribution rather than case-specific vertical spikes (Appendix~\ref{app:additional-attention-readouts}).

\textbf{Attention weights primarily follow temporal position, while high-attention frames change rapidly.}
On the no-switch test suite, the effective participating fraction of middle
frames is 58.6--89.4\%. High-attention sets change rapidly: mean continuous
membership lasts 1.22--2.23s, and their Jaccard overlap falls to 0.20--0.25 after
2s.

If middle-KV attention were driven by video-specific content, its temporal profile would vary across videos. To test this, we predict each video's head-mean attention over middle KV solely from the other 38 videos' average at matched layer, query, and key positions. This content-blind leave-one-video-out template explains $R^2=0.77$--$0.93$ of frame-level attention variance after normalization over the middle region. Moreover, under matched layer, query time, candidates, and budget, top-$k$ selection using a video's own attention captures only 0.2--3.6 percentage points more future attention on those candidates than the shared template alone (Appendix~\ref{app:position-template-analysis}). Thus, a shared temporal template explains most variation in middle-KV attention and captures most of its predictive value for future attention.

\textbf{High-attention selection shows no clear next-chunk identity gain over random selection.}
Once coarse temporal position is controlled, does ranking frames by attention \emph{within} each time interval still identify better references? Branching from clean prefixes near 20s, we generate the next chunk while retaining 25\%, 50\%, or 75\% of scored middle frames. We divide middle history into four temporal bins and match per-bin quotas between high-attention selection (scored over the last three completed chunks) and random selection. Across four backbones (ten cases each), high-attention retention yields no clear next-chunk identity gain over random selection at any budget: paired 95\% intervals for ArcFace similarity differences span zero everywhere except at 25\% retention on HY-World~1.5, where random retention performs better (Figure~\ref{fig:attention-retention-arcface}; setup and subject DINO in Appendix~\ref{app:attention-retention}).

Trajectory readouts establish cross-video temporal regularity and rapid ranking turnover, while the matched-prefix intervention tests immediate retention value (Section~\ref{sec:policy-evaluation} further evaluates long-rollout attention selection).
\textbf{Therefore, we conclude that} attention to middle KV is broadly distributed rather than concentrated on a few specific historical frames, and that instantaneous score variations primarily reflect shared temporal position with rapid frame turnover; consequently, preferentially retaining high-attention frames offers no clear next-chunk identity advantage over random selection.
\begin{figure}[!htbp]
  \centering
  \includegraphics[width=290.0bp]{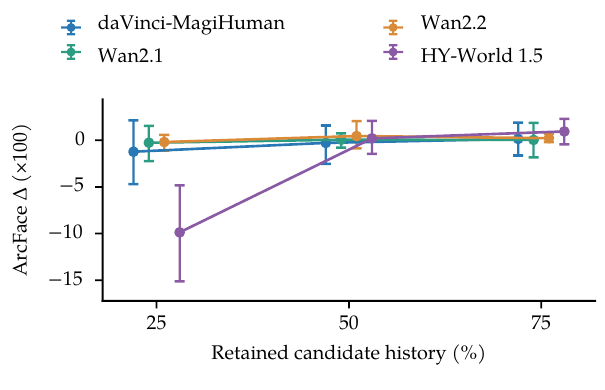}
  \caption{\textbf{No clear next-chunk identity benefit from high attention.}
  Next-chunk high-minus-random ArcFace ($\times100$) at 25/50/75\% retention with matched
  temporal-bin quotas. Missing faces receive zero; random averages three
  selections. Error bars: pointwise paired-bootstrap 95\% intervals (ten cases).
  Negative favors random.}
  \label{fig:attention-retention-arcface}
\end{figure}

\subsection{Middle KV serves as a persistent visual reference}
\label{sec:history-contamination}
\label{sec:historical-kv-not-event-memory}
Having examined how middle KV is attended to, we next study how its stored content shapes subsequent generation and whether visual similarity to the latest generated state reliably guides middle-KV selection.

\textbf{Repeating a prompted action does not require direct access to the earlier action KV.}
\label{sec:matched-event-retrieval}
Each test video shares a three-part prefix---for example, a person first stands still, then bows their head (the \emph{source-action} segment), and then returns to standing still---after which we branch from the exact same history into four prompts (Table~\ref{tab:sequence-probes}): describing bowing again (\emph{Same action}), prompting ``repeat the earlier action'' without naming bowing (\emph{``Same as before''}), describing a new action such as raising a hand (\emph{Different action}), or keeping the person still (\emph{No action}). Our paired analysis includes all 56 histories where native Full KV completes the target action when the prompt names it.

Under \emph{Same action}, mean attention to the source-action segment shows no large increase over the other three prompts (Table~\ref{tab:sequence-probes}), and masking that segment's video KV still preserves target-action completion in all 56/56 histories. Under \emph{``Same as before''}, native Full KV completes the target action in 0/56 histories and likewise shows no large increase in source-segment attention (Appendix~\ref{app:sequence-prompt-statistics}). Thus, under this protocol, repeating a prompted action does not require direct access to the earlier action KV, and retaining that KV is also insufficient to execute the action when the prompt only refers to the earlier action without describing it.
\begin{table}[!htbp]
\centering
\caption{\textbf{Attention allocated to the source-action segment (\%) across four queries.} Measurements cover all layers and all spatial queries at the first denoising step of the first query block. Values are means $\pm$ sample SD across histories, with 22, 11, and 23 histories for daVinci, Wan2.1, and Wan2.2, respectively. Wan2.1 uses the Self-Forcing DMD model based on Wan2.1-T2V-1.3B.}
\label{tab:sequence-probes}
\small
\setlength{\tabcolsep}{2pt}
\begin{tabular*}{\columnwidth}{@{\extracolsep{\fill}}lrrrr@{}}
\toprule
Backbone & \shortstack{Same\\action} & \shortstack{``Same as\\before''} & \shortstack{Different\\action} & \shortstack{No\\action}\\
\midrule
daVinci & $31.0\pm1.3$ & $30.7\pm1.4$ & $30.2\pm1.2$ & $30.7\pm1.5$\\
Wan2.1 & $10.9\pm1.1$ & $10.7\pm1.0$ & $10.6\pm1.1$ & $10.9\pm1.0$\\
Wan2.2 & $13.5\pm0.8$ & $13.5\pm0.9$ & $13.3\pm0.8$ & $13.5\pm0.8$\\
\bottomrule
\end{tabular*}
\end{table}

\begin{figure}[!htbp]
  \centering
  \includegraphics[width=459.0bp]{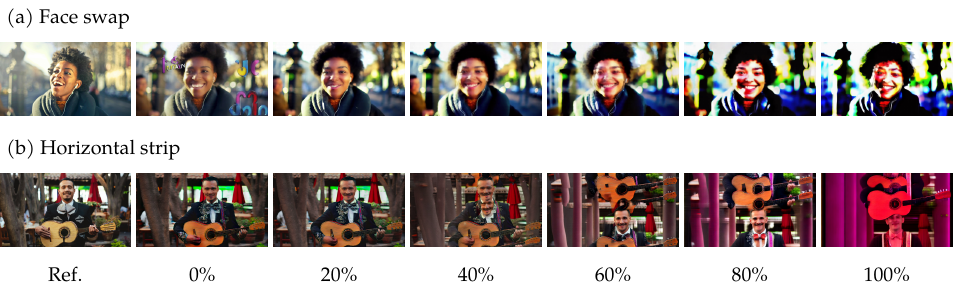}
  \caption{\textbf{Middle KV corruption propagates to later frames.}
  Frames at 48s; columns show the reference and fractions of eligible middle
  states corrupted (0--100\%). Sink, recent, and current states remain clean.
  (a) Face swaps change identity. (b) Horizontal-strip perturbations introduce
  spatial distortions.}
  \label{fig:history-contamination-replay}
\end{figure}

\paragraph{Perturbations to middle KV propagate to subsequent frames.}
To test whether subsequent generation instead relies on middle KV as a visual reference and inherits cached degradation, we inject controlled visual corruption into retained middle KV while keeping the sink, recent window, current block, and unselected states clean.
Under matched generation settings, we corrupt nested fractions of middle-KV slots via face-swap replay (simulating identity drift) or horizontal-strip replay (simulating structural distortion).
Both perturbations propagate into later generated frames (Figure~\ref{fig:history-contamination-replay}), and identity similarity drops monotonically as the corrupted fraction increases (Appendix Figures~\ref{fig:history-contamination-face-swap-quant} and~\ref{fig:history-contamination-hstrip-quant}).

These interventions establish that middle KV serves as a persistent visual reference for subject identity, appearance, and scene structure, while visual errors cached in middle KV also propagate to subsequent frames.

\textbf{Selecting history by similarity to the latest generated frame reinforces drift.}
Because autoregressive errors accumulate over long rollouts, the latest generated frame itself increasingly carries visual drift; using this drifted state as a retrieval query can favor similarly degraded recent frames over clean early references. Offline probes across all four backbones show this pattern: when ranking 1-FPS historical frames on drifted sink-plus-recent trajectories by DINO cosine similarity to the latest frame under matched budgets, similarity selection chooses more recent, more redundant, and lower-identity frames than even uniform random sampling (Appendix~\ref{app:visual-similarity-probes}).

Online Wan2.1 retrieval logs (LongLive-RAG, 39 cases) show a similar pattern. From 30--60s to 120--200s, mean retriever cosine similarity to the latest state rises from 0.836 to 0.890, while normalized reference age falls from 0.302 to 0.105, ArcFace similarity from 0.238 to 0.063 (missing faces assigned zero), face-detection coverage from 100.0\% to 72.6\%, and MUSIQ quality from 0.697 to 0.512 (Appendix~\ref{app:visual-similarity-probes}).

\textbf{Therefore, we conclude that} middle KV primarily serves as a persistent visual reference for subject and scene consistency whose cached errors also propagate forward; consequently, selecting history by similarity to the latest generated state becomes counterproductive as drift accumulates, because it preferentially recycles recently degraded and redundant references.
\begin{figure}[!htbp]
\centering
\includegraphics[width=459bp]{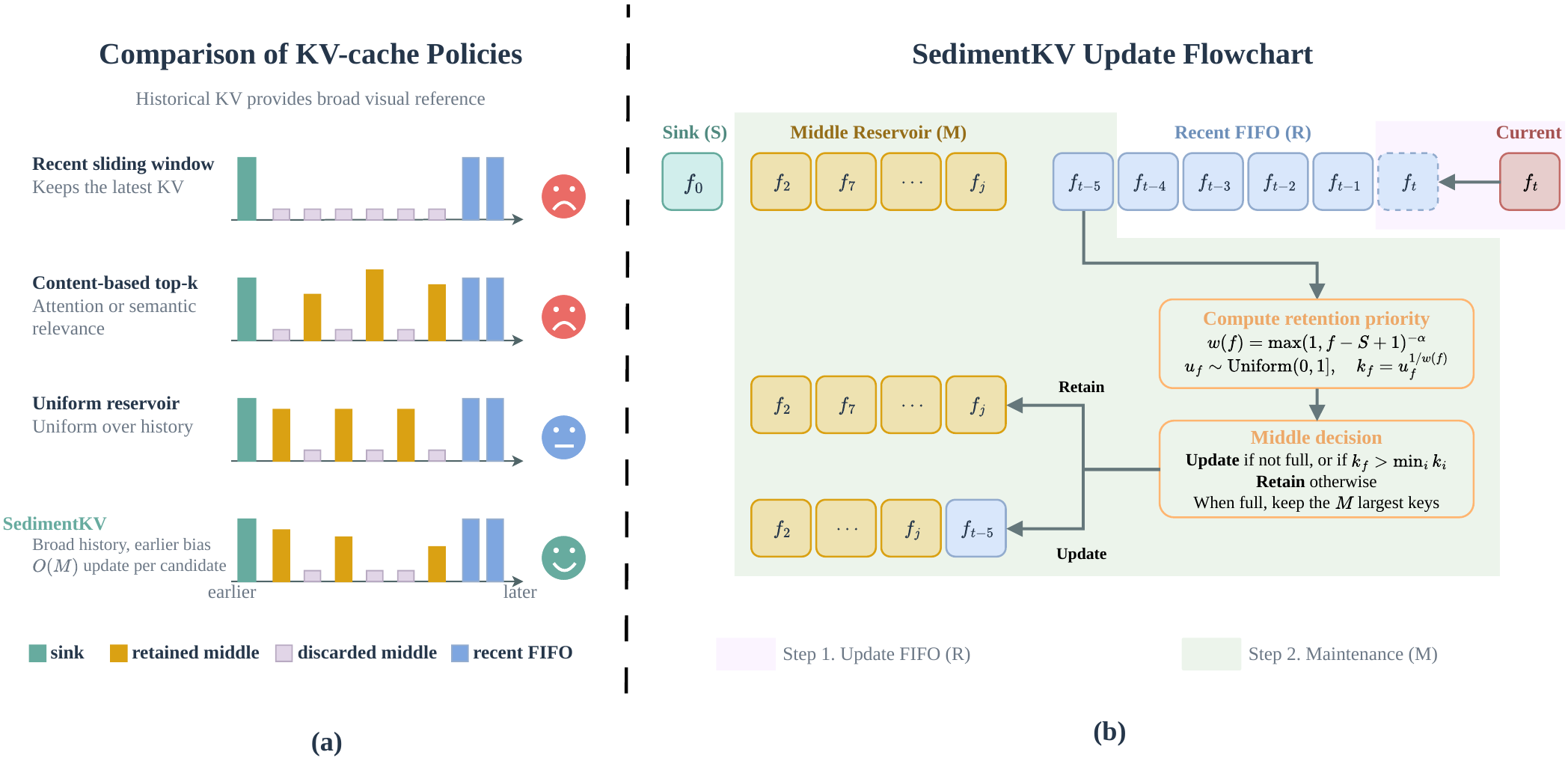}
\caption{\textbf{SedimentKV.} (a) Comparison of KV
retention policies. (b) SedimentKV preserves sink and recent states and maintains a
bounded middle reservoir using temporally weighted random priorities,
covering history while favoring earlier states.}
\label{fig:twr-mechanism}
\end{figure}

\section{SedimentKV}
\label{sec:mechanism-to-policies}

Section~\ref{sec:mechanism-evidence} motivates two principles: broad historical coverage and preferential retention of earlier visual references with less accumulated drift. We implement them in \textbf{SedimentKV}, a training-free, content-agnostic KV-cache policy, through an online middle reservoir and early-time survival weighting, respectively (Figure~\ref{fig:twr-mechanism}): like sediment settling over time, earlier frames receive larger sampling weights and are more likely to draw high priorities that keep them in the reservoir, while later frames still enter probabilistically to maintain broad coverage.

\subsection{Reservoir coverage}
\label{subsec:reservoir-coverage}

SedimentKV divides a fixed latent-frame KV budget \(B\) into \(S\) sink slots, a recent window of size \(R\), and a middle reservoir of \(M=B-S-R\) slots (cache configurations and backbone-specific update schedules are specified in Section~\ref{sec:policy-evaluation}).
The sink preserves the initial anchor, the recent window supports local continuity, and the middle reservoir retains non-recent states.
New states enter the recent window chronologically; when it grows beyond \(R\), the oldest state becomes a middle candidate, and if a model call adds several frames, candidates are processed chronologically with one random draw each.

Uniform Reservoir applies Algorithm~R~\citep{vitter1985random} to the same candidate stream and cache layout, giving every eligible state marginal retention probability \(M/n\) after \(n\ge M\) candidates (Appendix~\ref{app:uniform-reservoir-details}).
KV states in the middle reservoir are sorted by frame index and written back as Equation~\ref{eq:cache-order}, forming an equal-weight baseline that isolates the value of broad historical coverage under the same cache layout and candidate stream.
\begin{equation}
\label{eq:cache-order}
[\text{sink} \mid \text{sorted middle reservoir} \mid \text{recent}].
\end{equation}

\begin{table}[!htbp]
\centering
\small
\renewcommand{\arraystretch}{1}
\caption{\textbf{T2V comparison: a 128-prompt MovieGenBench subset~\citep{polyak2024moviegen}, 240s.}
Shared Self-Forcing DMD weights (Wan2.1-T2V-1.3B) and generation protocol;
baseline cache settings follow their papers or code (Appendix~\ref{app:t2v-settings}).
Subject/Background Consistency: official VBench-Long slow--fast fusion.
Subject$_{c2c}$/Background$_{c2c}$: raw cross-clip scores using VBench-Long's
DINOv2/DreamSim functions on frames sampled every 2s, without mapping or fusion.
Scores: $\times100$. Bold/underline: best/second-best; Dynamic Degree is unranked.}
\label{tab:t2v-main-128}
\def\TTwoVQualityRows{
\toprule
Strategy & \shortstack{Subject\\Consistency$\uparrow$} & \shortstack{Background\\Consistency$\uparrow$} & \shortstack{Aesthetic\\Quality$\uparrow$} & \shortstack{Imaging\\Quality$\uparrow$} & \shortstack{Motion\\Smoothness$\uparrow$} & \shortstack{Dynamic\\Degree} & Subject$_{c2c}\uparrow$ & Background$_{c2c}\uparrow$ \\
\midrule
Deep Forcing & 96.83 & \underline{96.39} & \underline{61.75} & 69.65 & 97.85 & 63.03 & \underline{78.00} & \underline{82.34} \\
MemRoPE & 96.91 & 96.28 & 57.65 & 69.24 & 97.99 & 54.48 & 74.42 & 79.78 \\
Relax Forcing & 96.80 & 96.22 & 61.28 & 70.02 & 97.64 & 61.43 & 77.26 & 81.64 \\
LongLive-RAG & \underline{97.00} & 96.29 & 58.43 & \underline{70.16} & \underline{98.01} & 53.24 & 73.32 & 78.48 \\
TetherCache & 96.34 & 96.03 & 60.15 & 69.43 & 97.65 & 66.69 & 74.30 & 80.00 \\
\rowcolor{black!6} SedimentKV & \textbf{97.27} & \textbf{96.57} & \textbf{62.39} & \textbf{70.35} & \textbf{98.19} & 56.26 & \textbf{80.83} & \textbf{84.48} \\
\bottomrule
}
\FitTable{%
\begin{tabular}{lcccccccc}\TTwoVQualityRows\end{tabular}%
}
\end{table}

\subsection{Early-time survival weighting}
\label{subsec:early-time-survival-weighting}

MemRoPE notes that static sinks cannot reflect evolving scene content~\citep[Sec.~4.1]{memrope2026}.
Deep Forcing reports repetitive generation when excessively large sinks over-preserve early frames~\citep[App.~B]{deepforcing2026}, while Reward Forcing identifies initial-frame copying and diminished motion under static frame sinks~\citep{rewardforcing2026}.
These findings motivate favoring early references while maintaining coverage of the evolving middle history.

Let \(f\) be the zero-indexed absolute latent-frame index, where sink frames (\(f<S\)) do not enter the candidate stream and \(f-S+1\) is the one-based latent-frame index after the sink. SedimentKV assigns each eligible middle candidate the decaying weight in Equation~\ref{eq:temporal-weight}, draws \(u_f\sim\mathrm{Uniform}(0,1]\), and computes its Efraimidis--Spirakis key~\citep{efraimidis2006weighted} in Equation~\ref{eq:reservoir-key}:
\begin{equation}
\label{eq:temporal-weight}
w(f)=\max(1,f-S+1)^{-\alpha}.
\end{equation}
\begin{equation}
\label{eq:reservoir-key}
k_f=u_f^{1/w(f)}.
\end{equation}
For \(\alpha>0\), earlier candidates receive larger weights \(w(f)\) and are thus more likely to draw large keys \(k_f\), while every eligible candidate retains a nonzero admission probability.

The first \(M\) candidates fill the reservoir. Once full, let \(\tau=\min_{i\in\mathcal{M}}k_i\) be its smallest resident key; a new candidate is admitted whenever \(k_f>\tau\) (an event occurring with conditional probability \(1-\tau^{w(f)}\) given \(\tau\)), replacing the state with key \(\tau\) so the middle reservoir always holds the \(M\) largest keys seen so far (and any admitted state may still be replaced by a later candidate).

For numerical stability, the implementation compares the equivalent log-domain score in Equation~\ref{eq:log-reservoir-key}, via a linear scan costing \(O(M)\) time per candidate and \(O(M)\) storage independent of history length, using only frame indices, random draws, and resident scores.
\begin{equation}
\label{eq:log-reservoir-key}
\log w(f)-\log(-\log u_f).
\end{equation}
SedimentKV and Uniform Reservoir share the cache layout, candidate stream, retention seeds, and chronological writeback across all four backbones, isolating early-time weighting.

Reconnecting to the reference-quality probes in Section~\ref{sec:history-contamination} (Appendix~\ref{app:visual-similarity-probes}), temporal weighting (\(\alpha=1\)) selects earlier, less redundant, and higher-identity references than both current-frame similarity and uniform sampling on the shared trajectories across all four backbones (and current-frame similarity remains inferior even on cleaner SedimentKV-generated trajectories), while raising mean retained-reference identity in 120--200s Wan2.1 rollouts from 0.063 (LongLive-RAG) to 0.291.

\begin{table}[!htbp]
\centering\footnotesize
\renewcommand{\arraystretch}{1}
\caption{\textbf{T2V semantic alignment and GPU memory}, using
Table~\ref{tab:t2v-main-128}'s 128 videos per method. Overall Consistency:
VBench-Long ViCLIP video--text score ($\times100$). Instruction Following:
WorldModelBench ratings (0--3). Memory: mean peak allocated GPU memory over
three generation runs (GiB); LongLive-RAG also uses a CPU history archive.
Bold/underline: best/second-best.}
\label{tab:t2v-longrange-cost}
\def\TTwoVLongRows{
\toprule
Strategy & \shortstack{Overall\\Consistency$\uparrow$} & \shortstack{Instruction\\Following$\uparrow$} & \shortstack{Peak GPU Memory$\downarrow$\\(GiB)} \\
\midrule
Deep Forcing & 23.52 & 2.80 & 10.36 \\
MemRoPE & 22.80 & 2.69 & 12.89 \\
Relax Forcing & \underline{23.96} & \textbf{2.85} & 35.88 \\
LongLive-RAG & 22.01 & 2.68 & \textbf{7.89} \\
TetherCache & 23.34 & 2.71 & 21.00 \\
\rowcolor{black!6} SedimentKV & \textbf{24.19} & \underline{2.84} & \underline{9.72} \\
\bottomrule
}
\FitTable{%
\begin{tabular}{lccc}\TTwoVLongRows\end{tabular}%
}
\end{table}

\section{Policy evaluation}
\label{sec:policy-evaluation}
\begin{table}[!htbp]
\centering
\footnotesize
\renewcommand{\arraystretch}{1}
\caption{\textbf{I2V prompt-switch comparison on 39 cases per backbone.}
Videos last 240s (HY-World 1.5: 120s), with matched active KV budgets.
Uniform Reservoir/SedimentKV average six retention seeds per case. Instruction
Following (IF): WorldModelBench ratings (0--3); other metrics: $\times100$.
Bold/underline: best/second-best within each backbone. Definitions and
aggregation: Appendix~\ref{app:metrics}.}
\label{tab:main-long-horizon-prompt}
\def\ITwoVMainRows{
\toprule
Backbone & Strategy & FaceSim$\uparrow$ & ID Drop$\downarrow$ & Face Cov.$\uparrow$ & DINO$\uparrow$ & Scene Drift$\downarrow$ & Imaging$\uparrow$ & Q Drift$\downarrow$ & Smooth.$\uparrow$ & IF$\uparrow$ \\
\midrule
daVinci-MagiHuman & Sink+FIFO & 16.1 & 20.8 & 99.4 & 74.2 & 6.3 & \textbf{70.1} & 4.1 & 99.4 & \textbf{2.98} \\
 & Deep Forcing & 16.0 & 21.8 & 99.4 & 74.2 & 6.1 & \textbf{70.1} & 4.1 & 99.4 & \textbf{2.98} \\
 & Uniform reservoir & \underline{30.7} & \underline{16.2} & \underline{99.7} & \underline{82.1} & \underline{2.7} & \underline{69.8} & \underline{2.6} & \underline{99.5} & \textbf{2.98} \\
\rowcolor{black!6}  & SedimentKV & \textbf{40.4} & \textbf{5.5} & \textbf{99.9} & \textbf{85.1} & \textbf{1.1} & \underline{69.8} & \textbf{1.6} & \textbf{99.6} & \textbf{2.98} \\
\midrule
Wan2.1 & Sink+FIFO & 10.8 & 21.9 & 81.5 & 47.8 & 29.5 & 48.6 & 32.2 & 95.8 & 1.92 \\
 & Deep Forcing & 14.7 & 23.6 & 39.4 & 33.4 & 36.5 & 51.1 & 23.8 & 95.2 & 1.38 \\
 & Uniform reservoir & \underline{22.6} & \underline{7.2} & \textbf{100.0} & \underline{75.5} & \underline{9.4} & \underline{69.8} & \underline{5.4} & \textbf{99.3} & \underline{2.94} \\
 & LongLive-RAG & 15.3 & 21.2 & \underline{86.5} & 57.4 & 23.2 & 59.2 & 22.8 & \underline{97.1} & 2.50 \\
\rowcolor{black!6}  & SedimentKV & \textbf{26.9} & \textbf{2.7} & \textbf{100.0} & \textbf{80.5} & \textbf{2.4} & \textbf{72.1} & \textbf{2.3} & \textbf{99.3} & \textbf{2.98} \\
\midrule
Wan2.2 & Sink+FIFO & 15.6 & 41.5 & 74.7 & 50.8 & 27.9 & 48.7 & 21.3 & 98.7 & 1.94 \\
 & Deep Forcing & 25.6 & 36.5 & 30.4 & 27.4 & 31.9 & 30.4 & 36.1 & 93.8 & 1.34 \\
 & Uniform reservoir & \underline{27.9} & \underline{33.9} & \underline{97.4} & \underline{76.6} & \underline{8.8} & \underline{56.7} & \underline{9.4} & \underline{99.0} & \underline{2.72} \\
\rowcolor{black!6}  & SedimentKV & \textbf{41.8} & \textbf{25.0} & \textbf{99.6} & \textbf{84.8} & \textbf{3.5} & \textbf{60.5} & \textbf{3.9} & \textbf{99.3} & \textbf{2.82} \\
\midrule
HY-World 1.5 & Sink+FIFO & 43.6 & 65.6 & 72.6 & 58.8 & 37.3 & 66.2 & 12.3 & 99.0 & 2.08 \\
 & Deep Forcing & 46.3 & 68.6 & 63.2 & 54.0 & 38.1 & 65.2 & 11.9 & 98.7 & 1.96 \\
 & Uniform reservoir & \underline{53.0} & \underline{41.4} & \underline{86.3} & \underline{76.6} & \underline{18.2} & \underline{69.7} & \underline{6.0} & \underline{99.2} & \underline{2.45} \\
\rowcolor{black!6}  & SedimentKV & \textbf{56.5} & \textbf{34.5} & \textbf{89.6} & \textbf{79.8} & \textbf{17.2} & \textbf{69.9} & \textbf{4.9} & \textbf{99.4} & \textbf{2.49} \\
\bottomrule
}
\FitTable{%
\begin{tabular}{lcccccccccc}\ITwoVMainRows\end{tabular}%
}
\end{table}

\begin{figure}[!htbp]
  \centering
  \includegraphics[width=459.0bp]{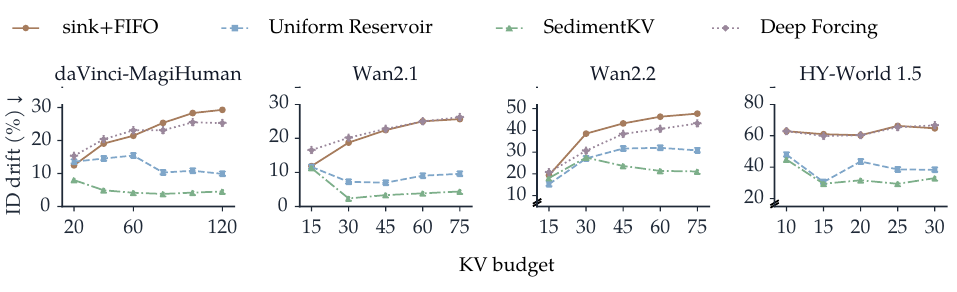}
  \caption{\textbf{Identity drift across KV budgets} (latent frames), on the
  no-switch suite at each backbone's longest horizon. Lower is better. SedimentKV
  improves over Sink+FIFO and Deep Forcing at every evaluated budget and over
  Uniform Reservoir at most points.}
  \label{fig:sec52-budget-scaling-arc-id-drop}
\end{figure}

We evaluate SedimentKV on 240s text-to-video generation across diverse scenes, cross-backbone image-to-video generation under matched active KV budgets, and cache-budget scaling to assess broad historical coverage and early-reference weighting.

\subsection{Text-to-video generation}
\label{sec:t2v-comparison}

To test generalization beyond the identity-focused probes, we use a fixed 128-prompt subset of MovieGenBench~\citep{polyak2024moviegen}
and the same pretrained Self-Forcing DMD checkpoint, matching prompts,
generation seed, and generation and evaluation protocols across methods.
Deep Forcing, MemRoPE~\citep{memrope2026}, Relax Forcing~\citep{relaxforcing2026},
LongLive-RAG, and TetherCache~\citep{tethercache2026} cover attention- and similarity-based
selection, memory aggregation, and historical retrieval.
Each baseline retains the KV-cache configuration specified in its paper or
official implementation (Appendix~\ref{app:t2v-settings}).

SedimentKV uses \(\alpha=1\), retention seed 0, \(S/M/R=1/11/4\), and a physical capacity of 21 latent-frame KV slots.

At 240s, SedimentKV improves cross-clip subject/background consistency by 2.84/2.14 points over the strongest respective baselines (Table~\ref{tab:t2v-main-128}), with IF of 2.84/3 and mean peak allocated GPU memory of 9.72\,GiB (Table~\ref{tab:t2v-longrange-cost}).
Appendix~\ref{app:complete-comparisons} reports 60s results and full cost statistics.

\subsection{Image-to-video generation}
\label{sec:five-strategy-comparison}

Across four backbones, we compare Sink+FIFO, Deep Forcing, Uniform
Reservoir, LongLive-RAG, and SedimentKV on the prompt-switch test suite (Table~\ref{tab:main-long-horizon-prompt}),
which tests visual retention while action instructions change.
Within each backbone, input images, prompts,
generation seeds, generation settings, durations, and active KV budgets are
matched. Sink+FIFO retains
sink and recent states; Uniform Reservoir shares SedimentKV's layout and candidate
stream, isolating temporal weighting.
LongLive-RAG is evaluated on Wan2.1 using
its released retrieval encoder. Appendix~\ref{app:i2v-comparison-settings}
details cache configurations, baseline implementations, and aggregation.
\textbf{Main results.} At the longest prompt-switch horizon (Table~\ref{tab:main-long-horizon-prompt}), SedimentKV achieves the highest FaceSim and DINO similarity and the lowest identity, scene, and quality drift on all four backbones. IF matches or exceeds Uniform Reservoir across backbones, supporting consistency under changing instructions.
Appendix~\ref{app:five-strategy-tables} reports no-switch and shorter-horizon
results; Appendix~\ref{app:i2v-dynamics} interprets Dynamic Degree jointly with
quality and face coverage. Figure~\ref{fig:sec51-wan21-policy-visual-comparison}
in Appendix~\ref{app:five-strategy-tables}
provides a qualitative no-switch comparison.

\subsection{Budget scaling}
\label{sec:reservoir-budget-scaling}

Across matched budget grids, SedimentKV reduces ID drift relative to Sink+FIFO and Deep Forcing at every budget and Uniform Reservoir at most budgets (Figure~\ref{fig:sec52-budget-scaling-arc-id-drop}). Early weighting also improves quality over unbiased and late weighting at 60s and 240s (Appendix~\ref{app:cache-weight-ablations}), supporting its benefit beyond reservoir coverage.

\section{Conclusion}
\label{sec:conclusion}

Middle KV causally improves long-range consistency through distributed attention to visual references that can also propagate drift. These findings motivate SedimentKV, a training-free, content-agnostic policy combining bounded reservoir coverage with early-reference weighting for online, unknown-length video streams. Evaluations across diverse backbones demonstrate improved visual consistency over rollouts up to 240 seconds while preserving quality and instruction following.

\par\par\bigskip
\appendix
\begingroup
\setlist[itemize]{nosep,topsep=3pt}
\begin{samepage}
\section*{Appendix}
\makeatletter
\@ifundefined{FloatBarrier}{
  \def\@fb@botlist{\@botlist}
  \def\@fb@topbarrier{\suppressfloats[t]}
  \def\FloatBarrier{\par\begingroup\let\@elt\relax
    \edef\@tempa{\@fb@botlist\@deferlist\@dbldeferlist}
    \ifx\@tempa\@empty\else
      \ifx\@fltovf\relax
        \if@firstcolumn\clearpage\else\null\newpage\FloatBarrier\fi
      \else\newpage\let\@fltovf\relax\FloatBarrier\fi
    \fi\endgroup\@fb@topbarrier}
}{}
\makeatother

\section*{Appendix contents}
\phantomsection
\label{app:contents}

\begin{itemize}
  \item \hyperref[app:evaluation-setup]{Appendix~\ref*{app:evaluation-setup}: Evaluation setup}
  \item \hyperref[app:metrics]{Appendix~\ref*{app:metrics}: Evaluation protocol}
  \item \hyperref[app:additional-attention-readouts]{Appendix~\ref*{app:additional-attention-readouts}: Additional historical attention readouts}
  \item \hyperref[app:attention-retention]{Appendix~\ref*{app:attention-retention}: Attention-ranked retention and next-chunk generation}
  \item \hyperref[app:five-strategy-tables]{Appendix~\ref*{app:five-strategy-tables}: Complete I2V results and Dynamic Degree}
  \item \hyperref[app:uniform-history-contamination]{Appendix~\ref*{app:uniform-history-contamination}: Controlled history interventions}
  \item \hyperref[app:sequence-similarity]{Appendix~\ref*{app:sequence-similarity}: Action sequences and visual-similarity probes}
  \item \hyperref[app:complete-comparisons]{Appendix~\ref*{app:complete-comparisons}: Additional T2V results and temporal weighting}
\end{itemize}

\end{samepage}
\endgroup
\section{Evaluation setup}
\label{app:evaluation-setup}

\subsection{Models and cache budgets}
\label{app:four-backbones}

We compare historical KV retention in four frozen autoregressive image-to-video (I2V) systems.

\paragraph{daVinci-MagiHuman.}
We use the frozen step-5000 deployment checkpoint of a causal streaming
adaptation based on the daVinci-MagiHuman architecture~\citep{davincimagihuman2026}.
The deployed model has 40 transformer layers. Our inference configuration uses
four denoising steps, a streaming VAE, and 25 FPS output.

\paragraph{Wan2.1.}
We use the Wan2.1-T2V-1.3B network with the frozen Self-Forcing DMD (distribution matching distillation)
checkpoint~\citep{wan2025,selfforcing2025}. Our local wrapper uses an
Echo-Forcing-based inference pipeline~\citep{echoforcing2026}: it encodes the
reference image with the VAE and passes the result as initial latent context
for image-to-video generation. Generation uses four denoising steps, the
streaming VAE path, and 16 FPS output.

\paragraph{Wan2.2.}
We use the Wan2.2-TI2V-5B network with the frozen LongLive-2.0 checkpoint
in image-to-video mode~\citep{wan2025,longlive22026}. Generation uses four
sampling steps. The initial image is encoded with the native Wan VAE, and the
generated frames are decoded with MG-LightVAE v2 from Matrix-Game-3.0,
using the decoding option supported by the LongLive-2.0 release.

\paragraph{HY-World 1.5.}
We use the HunyuanVideo-1.5 base checkpoint together with the frozen
HY-WorldPlay distilled autoregressive
checkpoint~\citep{hunyuanvideo15_2025,worldplay2025}. This combined execution is
called HY-World 1.5 throughout the paper. Generation follows the frozen 24 FPS
runtime settings.

The budget $B$ counts resident latent-frame KV slots, including the fixed sink;
the current generation block remains visible. Table~\ref{tab:backbone-cache-settings}
specifies budget units and generation blocks. Equal $B$ across backbones need
not imply equal token counts, history duration, or computation, so policy
comparisons match budgets within each backbone.
\begin{table}[!htbp]
\centering
\small
\setlength{\tabcolsep}{7pt}
\renewcommand{\arraystretch}{1.12}
\caption{Backbone-specific budget and cache settings.}
\label{tab:backbone-cache-settings}
\FitTable{%
\begin{tabular}{@{}llll@{}}
\toprule
Backbone & Budget parameter & Budget-scaling grid & Generation seed \\
\midrule
daVinci-MagiHuman & window\_frames & $\{20,40,60,80,100,120\}$ & 42 \\
Wan2.1 & local\_attn\_size & $\{15,30,45,60,75\}$ & 0 \\
Wan2.2 & local\_attn\_size & $\{15,30,45,60,75\}$ & 0 \\
HY-World 1.5 & memory\_frames & $\{10,15,20,25,30\}$ & 42 \\
\midrule
Backbone & \multicolumn{2}{l}{One budget unit} & Generation block \\
\midrule
daVinci-MagiHuman & \multicolumn{2}{l}{One latent-frame KV slot} & 0.8s \\
Wan2.1 & \multicolumn{2}{l}{One slot with 1560 spatial tokens} & Three slots, 0.75s \\
Wan2.2 & \multicolumn{2}{l}{One slot with 880 spatial tokens} & Eight slots, 1.333s \\
HY-World 1.5 & \multicolumn{2}{l}{One latent-frame KV slot} & Native memory-frame block \\
\bottomrule
\end{tabular}%
}
\end{table}

The policy comparisons in Section~\ref{sec:policy-evaluation} and
Appendix~\ref{app:five-strategy-tables} use one fixed budget per backbone:
$B=60$ for daVinci-MagiHuman, $B=45$ for Wan2.1 and Wan2.2, and $B=30$ for
HY-World 1.5. The full grids in Table~\ref{tab:backbone-cache-settings} are used
for the budget-scaling analysis.

Within each backbone and input suite, policies share the initial frame, prompts,
generation seed and settings, evaluation endpoints, and total cache budget.
To compare history selection under matched window partitions, all middle-bearing
I2V policies also share $(S,M,R)=(1,B-6,5)$; Sink+FIFO uses $(1,0,B-1)$
(Appendix~\ref{app:i2v-comparison-settings}).
Generation seeds are distinct from the retention seeds in
Appendix~\ref{app:stochastic-policies}.

\subsection{No-switch test suite}
\label{app:input-suites}
\label{app:input-standard}

This subsection specifies the frozen first frames and no-switch inputs.
Prompt-switch actions and timing are described in Appendix~\ref{app:input-promptswitch};
the separate four-stage action sequences and generated neutral I2V reference
images are described in Appendix~\ref{app:input-action-sequence}.

The no-switch suite contains 39 frozen cases (case00--case38) from the
VBench-I2V single-human pool~\citep{huang2025vbenchpp}, selected for a clearly
identifiable person in the first frame. All backbones and policies share these
cases. The first frame, English event, identifier, and backbone-specific native
prompt adapter are fixed before generation.

The prompt remains fixed throughout each generated video. The four backbones
receive the same underlying event through their frozen native prompt formats.
Generation lasts 240.8s for daVinci-MagiHuman, 240.75s for Wan2.1, 241.333s for
Wan2.2, and 121s for HY-World 1.5. The I2V policy tables report 60s and 240s prefixes
for the first three backbones, and 60s and 120s for HY-World 1.5.

\subsection{Prompt-switch test suite}
\label{app:input-promptswitch}

The prompt-switch test suite reuses the same 39 frozen first frames. Each case has a
scene-compatible sequence of actions. Segment lengths are sampled reproducibly
from 4s, 8s, and 12s, and the complete timeline is frozen before generation.
For a given case, all cache policies receive the same action sequence and switch
times. The nominal action identities and switch times are also shared across
backbones, while the wording follows each backbone's native prompt format.

\paragraph{Case-specific schedules.}
Policy comparisons use case-specific frozen timing and action sequences.
Native generation boundaries can shift a nominal switch
slightly. In Wan2.1, which advances in 0.75s blocks, the largest shift is 0.25s.
The final native generation step repeats the last prompt and does not introduce
a new action.

\paragraph{Shared schedule.}
The aggregate temporal readout instead aligns segment boundaries across all
39 cases, retaining scene-specific action text. This shared-boundary control
supports cross-case attention analysis; policy tables use the case-specific
schedules above.

\subsection{Action-sequence inputs}
\label{app:input-action-sequence}
The action probes use sequences with an initial neutral pose,
a first action, a neutral reset, and a request to repeat the first action
or perform an unseen action. daVinci-MagiHuman and Wan2.2 use generated
neutral reference images. Self-Forcing DMD uses its native text-to-video (T2V) path without an input
image. These inputs are separate from the 39-case I2V suites.
Appendix~\ref{app:sequence-prompt-statistics} specifies the actual coverage.

\subsection{Text-to-video inputs}
\label{app:input-t2v}

\paragraph{Prompts.}
We use the first 128 entries (indices 0--127) of the expanded MovieGenBench
prompt list~\citep{polyak2024moviegen} released by Deep Forcing~\citep{deepforcing2026}.
Prompts are passed to the
model unchanged, without further rewriting, mid-video prompt switches, or an
input first-frame image. The temporal-weight ablation in
Appendix~\ref{app:cache-weight-ablations} uses the first ten prompts from the same
ordered list (indices 0--9).

\paragraph{Shared generation protocol.}
All T2V methods share frozen Self-Forcing DMD weights based on
Wan2.1-T2V-1.3B~\citep{wan2025,selfforcing2025}, using the native text-to-video
path without an input image, separately from the I2V wrappers in
Appendix~\ref{app:evaluation-setup}. We use $832\times480$ resolution,
16~FPS, three latent frames per autoregressive block, a four-step denoising
schedule $[1000,750,500,250]$, and generation seed 1356145.
Each prompt produces one 240s trajectory with 963 latent frames, decoded into
3849 RGB frames. In the multi-method comparison, the retention seed for
stochastic cache retention is fixed at 0 and is independent of the generation
RNG. Method-specific cache configurations appear in
Appendix~\ref{app:t2v-settings}.

\paragraph{Evaluation prefixes.}
The 60s and 240s evaluations use the first 960 and 3840 RGB frames,
respectively, of the same generated trajectory. The 60s videos are not
regenerated separately.

\section{Evaluation protocol}
\label{app:metrics}

\subsection{Sampling and case aggregation}
\label{app:metric-aggregation}

For I2V, FaceSim, DINO similarity, face detection coverage, Scene Drift,
and Imaging Quality use a planned 1 FPS sampling grid at
$0.5,1.5,\ldots,D-0.5$ seconds for a prefix of duration $D$. Timestamp lookup
uses the nearest encoded frame. Dynamic degree and Motion smoothness use the
frozen VBench sampling and normalization code~\citep{huang2023vbench}.

A metric is first computed for each case and then averaged with equal case
weight. For method $a$ at duration $D$,
\[
\bar m_{a,D}=\frac{1}{39}\sum_{c=1}^{39}m(V_{a,c,D}).
\]
Policy tables use all 39 cases per method, backbone, and duration, without
pooling frames across cases.

I2V visual metrics in the policy tables are multiplied by 100; IF, uncertainty
intervals, counts, and costs retain their explicitly stated units.
Higher values are better for FaceSim, DINO
similarity, Face detection coverage, Motion smoothness, and Imaging Quality.
Lower values are better for IDDrift, Scene drift, and Quality drift. Dynamic
degree is descriptive and has no preferred direction.

\subsection{Stochastic cache policies}
\label{app:stochastic-policies}

The I2V policy-comparison tables average Uniform Reservoir and SedimentKV
over six fixed retention seeds $\{0,1,2,3,4,5\}$ per case; budget curves use
retention seed 0. The generation seed in
Table~\ref{tab:backbone-cache-settings} stays fixed, so the retention seed
changes only cache admission and replacement decisions.

Let $m_{c,r}$ be one case-level metric for retention seed $r$. We first compute
\[
\bar m_c=\frac{1}{6}\sum_{r=0}^{5}m_{c,r},
\]
and then average $\bar m_c$ over the 39 cases. The six runs are repeated
retention samples, not independent cases.
Deterministic policies run once per case.

\paragraph{Uniform Reservoir update rule.}
\label{app:uniform-reservoir-details}
Uniform Reservoir uses Algorithm~R~\citep{vitter1985random} on the middle candidate stream defined in Section~\ref{subsec:reservoir-coverage}, with the same cache layout and chronological writeback as SedimentKV. Let \(n\) be the number of eligible candidates seen so far and \(M\) the middle capacity. The first \(M\) candidates fill the reservoir. For candidate \(n>M\), draw \(j\) uniformly from \(\{0,\ldots,n-1\}\); replace middle slot \(j\) if \(j<M\), and otherwise discard the candidate. Thus, after \(n\ge M\) candidates, every eligible state has marginal retention probability \(M/n\).

\subsection{Identity metrics}

\paragraph{FaceSim.}
At each planned 1 FPS timestamp, we detect and align the target face and extract
an
ArcFace R100 embedding~\citep{deng2019arcface}. The reference and generated
embeddings are L2 normalized. If $\mathcal F_{c,D}$ is the set of samples with
a valid target-face match, then
\[
\operatorname{FaceSim}(V_{c,D})=
\frac{1}{|\mathcal F_{c,D}|}
\sum_{t\in\mathcal F_{c,D}}
\left\langle \hat e_c^{\mathrm{ref}},\hat e_{c,t}\right\rangle.
\]
Detection failures, faces that are too small, and samples without a reliable
target association are excluded from this similarity mean and counted by Face
detection coverage. Higher is better.

\paragraph{IDDrift (identity drift).}
IDDrift is the signed decrease in FaceSim from the beginning to the end of a
video. Let $\mathcal T_D=(t_0,\ldots,t_{N-1})$ be the planned 1 FPS sampling
times and let
$n_D=\lceil0.15N\rceil$. The early window contains the first $n_D$ samples and
the late window contains the last $n_D$ samples. The first planned video sample
is included. For each planned sample, define
\[
\tilde s_t=
\begin{cases}
s_t, & \text{the target face is reliably matched and }s_t\text{ is finite},\\
0, & \text{otherwise}.
\end{cases}
\]
The table reports the signed difference
\[
\operatorname{IDDrift}(V_{c,D})=
\operatorname{mean}_{t\in W_{\mathrm{early}}}\tilde s_t-
\operatorname{mean}_{t\in W_{\mathrm{late}}}\tilde s_t.
\]
Lower is better. A positive value means that identity similarity is lower near
the end of the video. The signed difference is not replaced by its absolute
value or clipped at zero; negative values indicate higher late-window similarity.
Missing or unreliable target faces contribute zero to
this metric instead of being removed from the two fixed windows.

\paragraph{Face detection coverage (FaceCov.).}
Face detection coverage uses the same planned samples and target association as
FaceSim,
\[
\operatorname{FaceCov}(V_{c,D})=
\frac{|\mathcal F_{c,D}|}{|\mathcal T_D|}.
\]
Coverage reports the fraction of planned samples with a valid target face;
FaceSim averages similarity only on those samples.

\subsection{Content and motion metrics}

\paragraph{DINO similarity.}
A frozen subject phrase is used with Grounding DINO and SAM to isolate the
reference subject and the generated subject
\citep{liu2024groundingdino,kirillov2023sam}. DINO ViT-B/16 features are L2
normalized~\citep{caron2021dino}. For the valid subject samples
$\mathcal S_{c,D}$,
\[
\operatorname{DINOSim}(V_{c,D})=
\frac{1}{|\mathcal S_{c,D}|}
\sum_{t\in\mathcal S_{c,D}}
\left\langle \hat d_c^{\mathrm{ref}},\hat d_{c,t}\right\rangle.
\]
Failed subject detections are excluded from the similarity mean. Higher is better.

\paragraph{Dynamic degree.}
We apply the official VBench Dynamic Degree evaluator~\citep{huang2023vbench}
to 2s clips, following the clip-level aggregation used by
VBench-Long~\citep{huang2025vbenchpp}. RAFT flow~\citep{teed2020raft} on sampled
frame pairs determines a binary dynamic label for each clip. We average these
labels within each video, then average retention seeds within each case for
stochastic policies, and finally average equally over the 39 cases. The reported
percentage is the mean fraction of clips classified as dynamic. It is
descriptive; neither direction is universally preferable.

\paragraph{Motion smoothness.}
We use the official VBench Motion Smoothness evaluator. It predicts intermediate
frames with the frozen interpolation model and compares them with the observed
frames. If $\operatorname{MAE}$ is the mean absolute interpolation error, then
\[
\operatorname{MotionSmoothness}(V)=
\frac{255-\operatorname{mean}(\operatorname{MAE})}{255}.
\]
Higher is better.

\paragraph{Scene drift.}
A frozen CLIP image encoder maps the first and last 5s windows to normalized
features~\citep{radford2021clip}. Each window contains five samples taken at 1 FPS.
We
average within each window, normalize the two means, and compute
\[
\operatorname{SceneDrift}(V_{c,D})=
1-\left\langle \bar c_{\mathrm{early}},\bar c_{\mathrm{late}}\right\rangle.
\]
Lower is better. This is the paper's long-range window comparison and is
reported as Scene drift rather than VBench Background Consistency.

\subsection{Quality metrics}

\paragraph{Imaging Quality (MUSIQ).}
We evaluate frames on the planned 1 FPS sampling grid with the MUSIQ model
trained on SPAQ, using
the frozen VBench-compatible resize and normalization
\citep{ke2021musiq,fang2020spaq}. If $q_t$ is the MUSIQ score divided by 100,
then
\[
\operatorname{ImageQuality}(V_{c,D})=
\frac{1}{|\mathcal T_D|}\sum_{t\in\mathcal T_D}q_t.
\]
Higher is better.

\paragraph{Quality drift.}
Using the same MUSIQ scores, we compare the first and last 5s windows,
\[
\operatorname{QualityDrift}(V_{c,D})=
\left|
\operatorname{mean}_{t\in W_{\mathrm{early}}}q_t-
\operatorname{mean}_{t\in W_{\mathrm{late}}}q_t
\right|.
\]
Lower is better.

\subsection{Text-to-video metrics}
\label{app:t2v-metrics}

Tables~\ref{tab:t2v-main-128} and~\ref{tab:t2v-longrange-cost} average quality
and instruction-following metrics equally over 128 T2V prompts
at 240s. Inputs and generation settings are specified in Appendix~\ref{app:input-t2v}. These results use generation seed 1356145 and retention seed 0 for
SedimentKV. Appendix Tables~\ref{tab:app-t2v-quality}
and~\ref{tab:app-t2v-long} report the corresponding 60s scores with the same
retention seed 0, averaged equally over the 128 prompts.
SedimentKV's cache settings
are specified in Section~\ref{sec:t2v-comparison}; baseline settings appear
in Appendix~\ref{app:t2v-settings}.

\paragraph{Subject and background consistency.}
Table~\ref{tab:t2v-main-128} uses the official VBench-Long slow--fast fusion:
the within-clip score and mapped cross-clip score each receive weight 0.5.
This evaluates both local continuity and long-range visual consistency.
Table~\ref{tab:app-t2v-quality} uses the same fusion at 60s,
computed per video before averaging equally over prompts. Its cross-clip
inputs use representative first frames from the official evaluator's
scene-split 2s clips and the same official mapping tables.
The Subject$_{c2c}$ and Background$_{c2c}$ columns in
Tables~\ref{tab:t2v-main-128} and~\ref{tab:app-t2v-quality}
separately report unfused cross-clip diagnostics using VBench-Long encoders.
We divide each video into consecutive,
non-overlapping 2s clips and take the first frame of each clip. In the official
implementation, we select DINOv2 ViT-B/14 features~\citep{dinov2_2023} for
subject consistency and DreamSim features~\citep{dreamsim2023} for background
consistency. The reported scores
are multiplied by 100. We do not fuse these cross-clip scores with the
within-clip components; they are not the final fused VBench-Long consistency
scores. The table labels abbreviate these explicitly defined cross-clip
quantities.

\paragraph{VBench dimensions.}
\emph{Aesthetic} measures visual aesthetics with VBench's frozen LAION linear
predictor on L2-normalized CLIP ViT-L/14 features~\citep{huang2023vbench}.
The evaluator applies its 224-pixel CLIP preprocessing and divides each
frame's raw aesthetic prediction by 10. Frame scores are averaged within
each evaluated clip, then clips within each video, and videos equally over
prompts; the displayed score is multiplied by 100. Higher is better.
\emph{Imaging} reports imaging quality measured by MUSIQ, reflecting technical
image quality such as blur and degradation. \emph{Dynamic} reports the fraction
of clips classified as dynamic by the RAFT-based evaluator, averaged within
each video and then equally over prompts. It is descriptive and unranked.
\emph{Smoothness} reports motion
smoothness measured by frame-interpolation error. \emph{Overall Consistency}
reports overall consistency between the prompt text and video using ViCLIP~\citep{wang2024internvid},
and appears in Tables~\ref{tab:t2v-longrange-cost} and~\ref{tab:app-t2v-long};
it measures semantic alignment, rather than consistency over time. These
dimensions use the frozen VBench-Long evaluation and aggregation code, and
their scores are multiplied by 100.

\paragraph{Instruction following.}
\emph{IF} is the WorldModelBench instruction-following score~\citep{li2025worldmodelbench}. The released
VILA evaluator receives the original generation prompt in the instruction
slot of its official template. Following the released judge's 16-frame
configuration, we uniformly sample 16 frames across the evaluated 60s or 240s prefix,
including the first and last frames of that prefix. Scores are
integers from 0 to 3 per video and are averaged over prompts without
multiplying by 100. This sampled-video rating is distinct from ViCLIP
semantic similarity.

\paragraph{Generation throughput and GPU memory.}
Core FPS measures 240s video generation after warm-up, excluding VAE decoding
and video encoding. All costs use a fixed prompt on an H100 and average
three measurements; SedimentKV uses retention seed 0. Table~\ref{tab:app-t2v-cost} reports means
for throughput (FPS) and peak allocated/reserved GPU memory (GiB).
LongLive-RAG additionally maintains a growing CPU history archive.

\subsection{Position template and future-attention coverage}
\label{app:position-template-analysis}

\paragraph{Attention participation and ranking turnover.}
We use the same 39 no-switch full-history attention dumps, averaging heads
within each layer. At each query, the middle candidate set $\mathcal M_q$
excludes sink, recent, and current states. For head-mean attention
$H_{c,l,q,j}$, define
\[
p_j=\frac{H_{c,l,q,j}}{\sum_{i\in\mathcal M_q}H_{c,l,q,i}},
\qquad
F_{c,l,q}=\frac{1}{|\mathcal M_q|\sum_{j\in\mathcal M_q}p_j^2}.
\]
The effective participating fraction $F$ is the inverse participation ratio
divided by the number of candidates: it equals one for uniform attention
and decreases as attention concentrates. Values are averaged over eligible
layers and queries within each video, then equally over videos.

High-attention sets contain the top $k$ temporal bins, with
$k=11,39,39,24$ for daVinci-MagiHuman, Wan2.1, Wan2.2, and HY-World 1.5,
respectively. Queries require at least $2k$ middle candidates. daVinci
attention dumps group five latent frames into one temporal bin; the other
backbones use latent-frame bins. Continuous membership is the duration of
an uninterrupted run in the layer-local top-$k$ set. Runs reaching the end
of the recorded trajectory are included. We average run lengths within
each video and convert query steps to seconds using each backbone's query
time grid, then average videos equally.

For ranking turnover, let $A_{l,q}$ and $A_{l,q'}$ be the top-$k$ sets at
queries $q$ and $q'$, both ranked over the same candidate set
$\mathcal M_q$ defined at the earlier query. Their Jaccard overlap is
\[
J_{l,q,q'}=\frac{|A_{l,q}\cap A_{l,q'}|}{|A_{l,q}\cup A_{l,q'}|}.
\]
We average eligible layers and query pairs within each video, then videos
equally. The target lag of 2s is rounded to the nearest native query step,
giving realized lags of approximately 1.60, 2.25, 2.666, and 1.935s,
respectively.
Table~\ref{tab:attention-participation-turnover} reports the four-backbone means;
$F$ is displayed as a percentage and membership duration in seconds.
\begin{table}[!htbp]
\centering
\small
\setlength{\tabcolsep}{2pt}
\caption{Attention participation and ranking turnover on the no-switch suite.
$k$ is the top-set size, $F$ the effective participating fraction, Membership
the mean continuous top-$k$ duration, and $J$ the top-set Jaccard overlap
at a target lag of 2s. Values are means over 39 videos per backbone.}
\label{tab:attention-participation-turnover}
\FitTable{%
\begin{tabular}{@{}lrrrr@{}}
\toprule
Backbone & $k$ & $F$ (\%) & \shortstack{Membership\\(s)} & \shortstack{$J$\\(target 2s)} \\
\midrule
daVinci-MagiHuman & 11 & 89.4 & 1.687 & 0.245 \\
Wan2.1 & 39 & 58.6 & 1.216 & 0.232 \\
Wan2.2 & 39 & 62.2 & 2.231 & 0.213 \\
HY-World 1.5 & 24 & 58.8 & 1.362 & 0.198 \\
\bottomrule
\end{tabular}%
}
\end{table}

\paragraph{Leave-one-video-out construction.}
We use the full-history attention readouts from the 39 videos in the no-switch
test suite, separately for each backbone. Let $H_{c,l,q,j}$ denote attention
averaged over heads for video $c$, layer $l$, query position $q$, and historical
key position $j$. The template for held-out video $c$ is
\[
T_{c,l,q,j}=\frac{1}{38}\sum_{c'\ne c}H_{c',l,q,j}.
\]
For the middle candidate set $\mathcal M_q$, excluding sink,
recent, and current states, normalize $H$ and $T$ separately over
$j\in\mathcal M_q$ to obtain $a_j$ and $\hat a_j$. At each layer and query,
\[
R^2_{c,l,q}=1-
\frac{\sum_{j\in\mathcal M_q}(a_j-\hat a_j)^2}
{\sum_{j\in\mathcal M_q}(a_j-\bar a)^2},
\qquad \bar a=|\mathcal M_q|^{-1}.
\]
We omit zero-variance distributions and average over eligible layers and
queries within each video, then equally over videos. Eligibility requires at
least $2k$ middle candidates, where $k$ is the middle selection budget: 11 blocks
for daVinci-MagiHuman, 39 frames for Wan2.1 and Wan2.2, and 24 frames for
HY-World 1.5. The resulting mean $R^2$ values are 0.878, 0.765, 0.788, and
0.933, respectively. This measures cross-video predictability at matched
positions.

\paragraph{Matched selection comparison.}
At each eligible layer and query, we select $k$ candidates using either
$H_{c,l,q,j}$ or $T_{c,l,q,j}$. Both rules use the same candidate set and
selection time. For selected set $S$ and later query $q'$, coverage is
\[
C(S;q')=
\frac{\sum_{j\in S}H_{c,l,q',j}}
{\sum_{j\in\mathcal M_q}H_{c,l,q',j}}.
\]
The denominator uses the original candidate set, not newly arriving history.
We evaluate target lags of 1, 2, 5, 10, 20, and 40 seconds, rounded to the
nearest query step, retaining only positive-step pairs available within each
backbone's rollout. Coverage is averaged over layers and valid query pairs
within each video, then equally over videos. Subtracting template-based coverage
from own-attention coverage gives gains of 0.002--0.036 across backbones and
available positive lags. These are absolute attention-coverage differences
(0.2--3.6 percentage points).
\begin{table}[!htbp]
\centering\small
\caption{Paired 0--60s mean ArcFace similarity changes in Figure~\ref{fig:core-middle-visibility-facesim-60s}. Brackets give 95\% confidence intervals.}
\setlength{\tabcolsep}{4pt}
\FitTable{%
\begin{tabular}{llc}
\toprule
Backbone & Suite & $\Delta$ [95\% CI] \\
\midrule
daVinci-MagiHuman & No-switch & +0.096 [0.076, 0.117] \\
Wan2.1 & No-switch & +0.049 [0.034, 0.066] \\
Wan2.2 & No-switch & +0.112 [0.089, 0.134] \\
HY-World 1.5 & No-switch & +0.073 [0.047, 0.100] \\
daVinci-MagiHuman & Prompt-switch & +0.100 [0.076, 0.125] \\
Wan2.1 & Prompt-switch & +0.045 [0.025, 0.066] \\
Wan2.2 & Prompt-switch & +0.113 [0.087, 0.140] \\
HY-World 1.5 & Prompt-switch & +0.067 [0.036, 0.099] \\
\bottomrule
\end{tabular}%
}
\end{table}

\subsection{Middle KV visibility uncertainty}
\label{app:middle-visibility-uncertainty}

For Figure~\ref{fig:core-middle-visibility-facesim-60s}, we first average valid
target-face similarities over the first 60 seconds within each case and then
compute the paired with-middle minus no-middle difference across 39 cases.
The percentile intervals use 10,000 paired case-bootstrap resamples with
bootstrap seed 20260926. They quantify case-sampling uncertainty; retention
seed is fixed at zero. All intervals exclude zero.

\section{Additional historical attention readouts}
\label{app:additional-attention-readouts}

\begin{figure}[!htbp]
\centering
  \includegraphics[width=360.0bp]{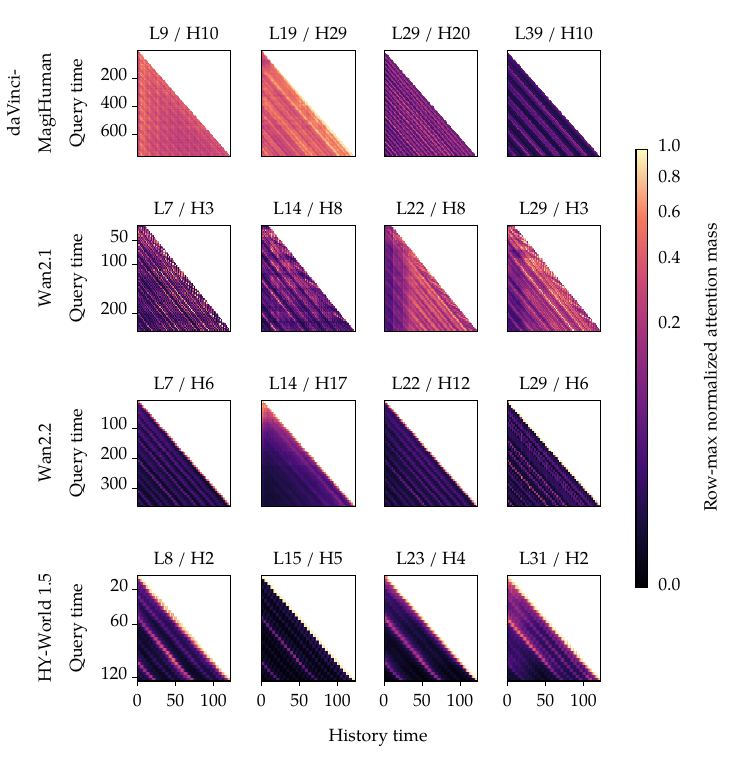}
  \caption{Additional layer- and head-specific historical KV readouts on the
  no-switch test suite. Rows correspond to backbones, and each column shows the
  layer and head named above the panel.}
  \label{fig:app-attention-selected-layer-heads-no-switch}
\end{figure}

\begin{figure}[!htbp]
\centering
  \includegraphics[width=360.0bp]{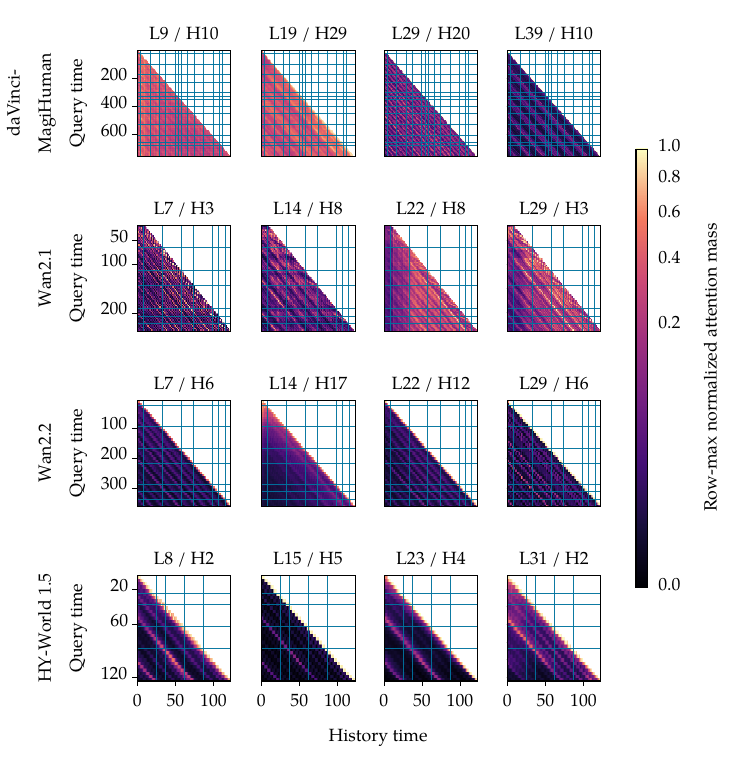}
  \caption{Additional layer- and head-specific historical KV readouts on the
  prompt-switch test suite. Rows correspond to backbones, and each column shows
  the layer and head named above the panel. Cyan lines mark prompt-switch
  boundaries.}
  \label{fig:app-attention-selected-layer-heads-prompt-switch}
\end{figure}

\begin{figure}[!htbp]
\centering
  \includegraphics[width=360.0bp]{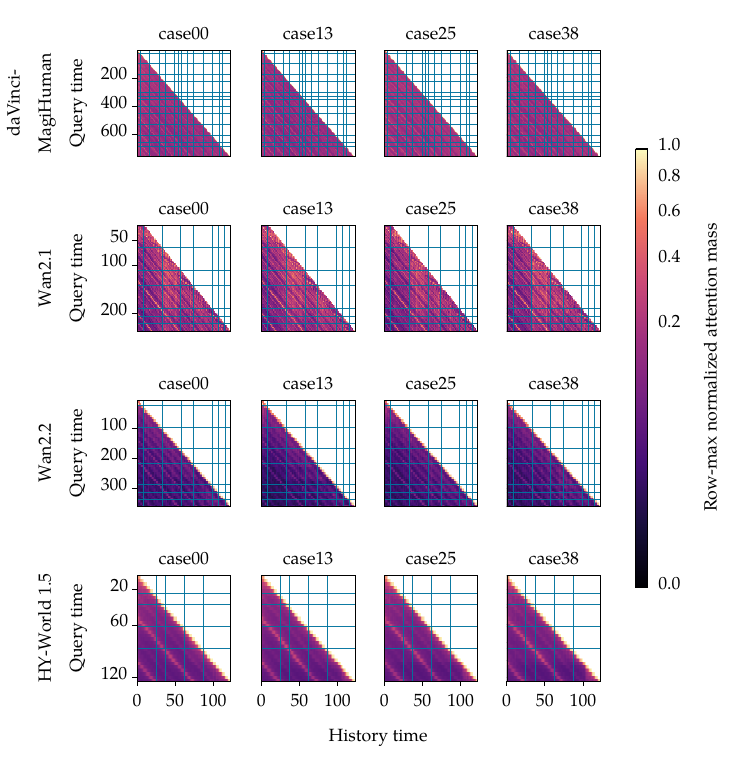}
  \caption{Additional case-level historical KV readouts on the prompt-switch
  test suite. Rows correspond to backbones, and columns show the same four cases
  (case00, case13, case25, and case38). Cyan lines mark prompt-switch boundaries.
  }
  \label{fig:app-attention-prompt-switch-four-cases}
\end{figure}

Figures~\ref{fig:app-attention-selected-layer-heads-no-switch}--\ref{fig:app-attention-prompt-switch-four-cases}
provide layer-, head-, and case-specific historical attention readouts.

\section{Attention-ranked retention and next-chunk generation}
\label{app:attention-retention}

\paragraph{Attention-ranked retention under matched temporal coverage.}
The experiment in Figure~\ref{fig:attention-retention-arcface} isolates the
retention value of attention ranking within matched temporal intervals.
We use ten fixed cases from the no-switch test suite on daVinci-MagiHuman,
Wan2.1, Wan2.2, and HY-World~1.5. At a native chunk boundary near 20s, each
case branches from the same clean prefix with identical prompts and generation
noise. Historical frames are scored using the last three completed native
chunks before intervention. No query from the evaluated chunk enters the ranking.

\begingroup\widowpenalty=10000\brokenpenalty=10000
We divide scored middle candidates into four consecutive temporal bins and
match the retained count in every bin between high-attention and random
retention, keeping temporal coverage and retained capacity matched.
The retained fraction is 25\%, 50\%, or 75\%; random selection uses three fixed
seeds. Fractions refer to scored candidates. Unscored middle frames, where
present, remain equally visible across selections, as do sink and recent KV.
The selected set stays fixed across layers, heads, and denoising steps while
generating exactly the next native chunk. Absolute positions are preserved.
\par\endgroup

\begin{figure}[!htbp]
  \centering
  \includegraphics[width=290.0bp]{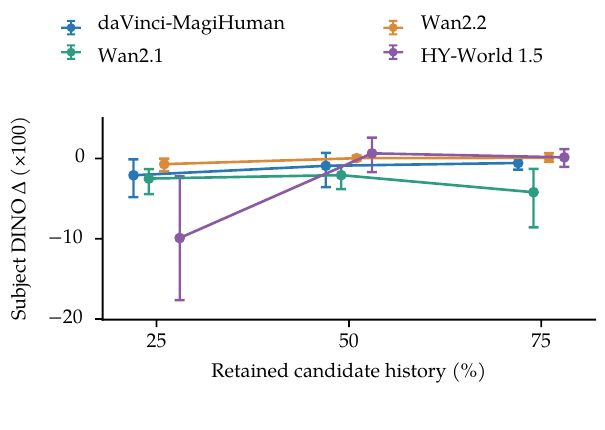}
  \caption{\textbf{Subject DINO under attention-ranked retention.}
  High-minus-random subject DINO differences ($\times100$). Bars show pointwise
  paired-bootstrap 95\% intervals over ten valid case pairs.
  Each random comparator averages three selections; negative values favor
  random retention.}
  \label{fig:attention-retention-dino}
\end{figure}

\paragraph{Endpoint and paired statistics.}
We evaluate only newly generated frames from that chunk, using eight uniformly
spaced samples. The native chunk contains 20 RGB frames at 25 FPS for
daVinci-MagiHuman, 12 at 16 FPS for Wan2.1, 32 at 24 FPS for Wan2.2, and
16 at 24 FPS for HY-World~1.5. HY uses the four-step distilled checkpoint
with native BF16 SDPA (FlashAttention).
Subject DINO measures similarity to the input reference using valid subject
measurements; coverage is reported separately, and missing measurements are
not replaced by zero. All subject-DINO contrasts in
Figure~\ref{fig:attention-retention-dino} contain ten valid case pairs.
For ArcFace, missing target-face measurements contribute zero to the planned
eight-frame mean. All ten cases remain in the identity analysis, including
cases with no detected face.

We subtract the mean of three random selections from the matched high-score
branch within each case, then average ten paired differences. Pointwise 95\%
percentile intervals use 10,000 case-bootstrap resamples (seed 1107), keeping
frames and random selections grouped by case.

\paragraph{Subject appearance readout.}
Figure~\ref{fig:attention-retention-dino} reports the same high-minus-random
contrast using subject DINO. High-attention retention reduces subject DINO on
Wan2.1 at all three budgets and on daVinci-MagiHuman and HY-World~1.5 at 25\%, with the
corresponding intervals below zero. The remaining intervals include zero,
including all three budgets on Wan2.2.

\section{Complete I2V results and Dynamic Degree}
\label{app:five-strategy-tables}

\subsection{Results on the no-switch test suite}

\begin{figure}[!htbp]
  \centering
  \includegraphics[width=260.0bp]{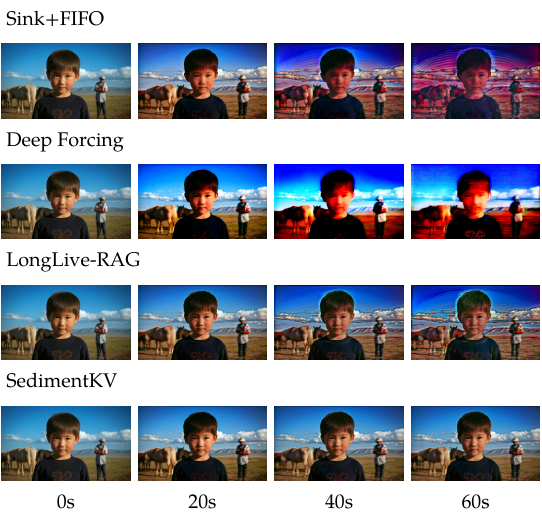}
  \caption{\textbf{No-switch Wan2.1 comparison} (60s, 45-latent-frame KV
  budget). Columns: approximately 0, 20, 40, and 60s. SedimentKV better preserves the
  subject's appearance and scene over time.}
  \label{fig:sec51-wan21-policy-visual-comparison}
\end{figure}

Table~\ref{tab:five-strategy-standard-current} reports all no-switch metrics
at 60s and the longest evaluation horizon in Appendix~\ref{app:input-standard}.
At each backbone's longest horizon, SedimentKV has the highest FaceSim and
lowest IDDrift. Figure~\ref{fig:sec51-wan21-policy-visual-comparison}
provides a matched qualitative comparison.
\begin{table}[!htbp]
\centering
\footnotesize
\setlength{\tabcolsep}{3pt}
\renewcommand{\arraystretch}{1}
\caption{Long-horizon policy comparison on the no-switch test suite at 60s
and the longest evaluation endpoint for each backbone. All methods use the
complete set of 39 cases. Uniform Reservoir and SedimentKV are averaged over six fixed
retention seeds within each case. Bold/underline mark the best/second-best distinct value within each backbone and horizon; ties share formatting. Dynamic is descriptive and is not ranked.
IDDrift, FaceCov., and Imaging denote signed identity drift
(ID Drop/ID drift/Identity drift), face detection coverage (Face Cov./Face det.),
and MUSIQ-based Imaging Quality (Image Q/Image quality), respectively;
Sink+FIFO is also labeled sink+fifo or sink+FIFO.}
\label{tab:five-strategy-standard-current}
\label{tab:five-strategy-standard-longest}
\FitTable{%
\begin{tabular}{llrrrrrrrrr}
\toprule
Backbone & Strategy & FaceSim$\uparrow$ & IDDrift$\downarrow$ & FaceCov.$\uparrow$ & DINO$\uparrow$ & Scene drift$\downarrow$ & Imaging$\uparrow$ & Q drift$\downarrow$ & Dynamic & Motion$\uparrow$ \\
\midrule
\multicolumn{11}{c}{\textbf{60s}} \\
\midrule
daVinci-MagiHuman & Sink+FIFO & 27.2 & 29.5 & 99.5 & 80.2 & 3.8 & \textbf{69.7} & 3.5 & 22.0 & 99.4 \\
 & Deep Forcing & 29.2 & 28.9 & 99.5 & 80.9 & 3.6 & \underline{69.5} & 3.2 & 21.0 & 99.4 \\
 & Uniform reservoir & \underline{40.9} & \underline{8.1} & \underline{99.9} & \underline{85.2} & \underline{1.0} & \underline{69.5} & \underline{2.1} & 11.8 & \underline{99.5} \\
\rowcolor{black!6} & SedimentKV & \textbf{44.1} & \textbf{4.4} & \textbf{100.0} & \textbf{86.0} & \textbf{0.5} & \underline{69.5} & \textbf{1.4} & 7.9 & \textbf{99.6} \\
\midrule
Wan2.1 & Sink+FIFO & 21.0 & 18.7 & \textbf{100.0} & 72.0 & 18.0 & 66.2 & 18.1 & 6.8 & \textbf{99.2} \\
 & Deep Forcing & 18.5 & 22.5 & \underline{93.5} & 64.3 & 23.0 & 59.2 & 25.6 & 3.3 & \underline{98.9} \\
 & Uniform reservoir & \underline{25.8} & \underline{7.6} & \textbf{100.0} & \underline{79.5} & \underline{5.0} & \underline{71.3} & \underline{3.6} & 5.8 & \textbf{99.2} \\
 & LongLive-RAG & 24.4 & 11.9 & \textbf{100.0} & 77.5 & 9.7 & 69.9 & 6.3 & 6.4 & \textbf{99.2} \\
\rowcolor{black!6} & SedimentKV & \textbf{28.1} & \textbf{3.7} & \textbf{100.0} & \textbf{81.5} & \textbf{1.7} & \textbf{72.4} & \textbf{1.9} & 8.0 & \textbf{99.2} \\
\midrule
Wan2.2 & Sink+FIFO & 37.4 & 46.2 & 92.6 & 74.0 & 18.2 & 59.0 & 11.8 & 32.3 & 99.2 \\
 & Deep Forcing & 34.8 & 61.7 & 68.2 & 60.3 & 27.4 & 43.4 & 35.7 & 56.0 & 98.4 \\
 & Uniform reservoir & \underline{47.2} & \underline{26.7} & \underline{98.7} & \underline{83.0} & \underline{5.6} & \underline{60.8} & \underline{5.0} & 17.4 & \underline{99.3} \\
\rowcolor{black!6} & SedimentKV & \textbf{55.7} & \textbf{10.8} & \textbf{99.8} & \textbf{87.0} & \textbf{1.6} & \textbf{61.6} & \textbf{2.8} & 16.8 & \textbf{99.4} \\
\midrule
HY-World 1.5 & Sink+FIFO & 52.4 & 41.2 & \underline{95.8} & 78.3 & 19.2 & 68.7 & 7.9 & 2.7 & \underline{99.5} \\
 & Deep Forcing & 53.9 & 45.6 & 92.8 & 78.1 & 21.8 & 68.8 & 7.3 & 5.5 & 99.3 \\
 & Uniform reservoir & \underline{59.8} & \underline{29.2} & 95.3 & \underline{86.0} & \underline{10.0} & \textbf{70.7} & \underline{3.4} & 3.8 & \underline{99.5} \\
\rowcolor{black!6} & SedimentKV & \textbf{62.6} & \textbf{21.4} & \textbf{97.1} & \textbf{88.2} & \textbf{7.8} & \underline{70.5} & \textbf{3.3} & 3.5 & \textbf{99.6} \\
\midrule
\multicolumn{11}{c}{\textbf{240s}} \\
\midrule
daVinci-MagiHuman & Sink+FIFO & 18.5 & 19.6 & \underline{99.7} & 76.3 & 5.4 & \textbf{70.0} & 3.6 & 20.6 & \underline{99.4} \\
 & Deep Forcing & 18.8 & 23.1 & 99.6 & 76.4 & 5.3 & \underline{69.9} & 3.9 & 21.7 & \underline{99.4} \\
 & Uniform reservoir & \underline{34.9} & \underline{12.5} & \textbf{100.0} & \underline{83.8} & \underline{2.0} & 69.8 & \underline{2.4} & 5.9 & \textbf{99.6} \\
\rowcolor{black!6} & SedimentKV & \textbf{42.1} & \textbf{4.4} & \textbf{100.0} & \textbf{85.7} & \textbf{0.8} & 69.7 & \textbf{1.5} & 5.4 & \textbf{99.6} \\
\midrule
Wan2.1 & Sink+FIFO & 11.9 & 22.2 & 70.8 & 44.3 & 31.4 & 47.3 & 30.0 & 14.7 & 96.2 \\
 & Deep Forcing & 13.7 & 22.8 & 38.7 & 31.8 & 36.0 & 47.6 & 29.2 & 26.1 & 93.7 \\
 & Uniform reservoir & \underline{22.2} & \underline{7.5} & \textbf{100.0} & \underline{75.0} & \underline{9.8} & \underline{69.3} & \underline{5.8} & 4.5 & \textbf{99.3} \\
 & LongLive-RAG & 14.6 & 23.5 & \underline{82.3} & 54.7 & 26.8 & 57.1 & 28.9 & 11.3 & 97.0 \\
\rowcolor{black!6} & SedimentKV & \textbf{26.8} & \textbf{2.9} & \textbf{100.0} & \textbf{80.5} & \textbf{2.5} & \textbf{71.7} & \textbf{2.6} & 6.8 & \underline{99.2} \\
\midrule
Wan2.2 & Sink+FIFO & 19.0 & 44.2 & 69.3 & 48.0 & 29.1 & 49.6 & 19.8 & 28.4 & 98.3 \\
 & Deep Forcing & 28.2 & 38.4 & 25.2 & 26.2 & 32.6 & 32.2 & 33.7 & 32.6 & 96.7 \\
 & Uniform reservoir & \underline{30.1} & \underline{33.3} & \underline{97.9} & \underline{76.2} & \underline{8.9} & \underline{57.5} & \underline{8.9} & 15.0 & \underline{99.1} \\
\rowcolor{black!6} & SedimentKV & \textbf{42.9} & \textbf{24.1} & \textbf{99.9} & \textbf{84.6} & \textbf{3.6} & \textbf{60.6} & \textbf{3.7} & 14.2 & \textbf{99.4} \\
\midrule
\multicolumn{11}{c}{\textbf{120s}} \\
\midrule
HY-World 1.5 & Sink+FIFO & 44.3 & 64.6 & 72.6 & 57.7 & 38.0 & 65.7 & 11.5 & 10.0 & 99.0 \\
 & Deep Forcing & 48.2 & 66.6 & 64.5 & 54.7 & \underline{37.4} & 65.1 & 15.7 & 8.7 & 98.8 \\
 & Uniform reservoir & \underline{53.4} & \underline{39.9} & \underline{87.3} & \underline{77.5} & \textbf{17.0} & \textbf{69.8} & \underline{5.6} & 6.1 & \underline{99.2} \\
\rowcolor{black!6} & SedimentKV & \textbf{56.0} & \textbf{36.3} & \textbf{91.0} & \textbf{80.2} & \textbf{17.0} & \underline{69.7} & \textbf{5.4} & 5.4 & \textbf{99.4} \\
\bottomrule
\end{tabular}%
}
\end{table}

\subsection{Results on the prompt-switch test suite}

Table~\ref{tab:five-strategy-prompt-current} reports the complete prompt-switch
results at 60s, including Dynamic Degree and face coverage.
Policies share each case's frozen action sequence and switch times
(Appendix~\ref{app:input-promptswitch}).
\begin{table}[!htbp]
\centering
\footnotesize
\setlength{\tabcolsep}{3pt}
\renewcommand{\arraystretch}{1}
\caption{Policy comparison on the prompt-switch test suite at 60s.
All methods use the complete set of 39
cases and the same frozen action schedule within each case. Uniform Reservoir
and SedimentKV are averaged over six fixed retention seeds. Bold/underline mark the best/second-best distinct value within each backbone; ties share formatting. Dynamic is descriptive and is not ranked.}
\label{tab:five-strategy-prompt-current}
\label{tab:five-strategy-prompt-longest}
\FitTable{%
\begin{tabular}{llrrrrrrrrr}
\toprule
Backbone & Strategy & FaceSim$\uparrow$ & IDDrift$\downarrow$ & FaceCov.$\uparrow$ & DINO$\uparrow$ & Scene drift$\downarrow$ & Imaging$\uparrow$ & Q drift$\downarrow$ & Dynamic & Motion$\uparrow$ \\
\midrule
\multicolumn{11}{c}{\textbf{60s}} \\
\midrule
daVinci-MagiHuman & Sink+FIFO & 25.4 & 31.9 & 99.4 & 78.4 & 5.0 & \textbf{69.8} & 3.7 & 32.5 & \underline{99.4} \\
 & Deep Forcing & 26.1 & 32.9 & 99.2 & 78.9 & 4.3 & \underline{69.6} & 3.5 & 33.0 & \underline{99.4} \\
 & Uniform reservoir & \underline{38.6} & \underline{12.1} & \underline{99.7} & \underline{84.3} & \underline{1.6} & 69.5 & \underline{2.2} & 18.8 & \textbf{99.5} \\
\rowcolor{black!6} & SedimentKV & \textbf{42.8} & \textbf{5.4} & \textbf{99.9} & \textbf{85.5} & \textbf{0.7} & \underline{69.6} & \textbf{1.5} & 11.1 & \textbf{99.5} \\
\midrule
Wan2.1 & Sink+FIFO & 20.9 & 18.5 & \textbf{100.0} & 72.2 & 17.7 & 67.2 & 16.0 & 6.9 & 99.1 \\
 & Deep Forcing & 19.4 & 21.7 & \underline{95.3} & 64.4 & 22.9 & 60.2 & 23.5 & 2.6 & 98.9 \\
 & Uniform reservoir & \underline{26.0} & \underline{7.3} & \textbf{100.0} & \underline{79.6} & \underline{4.8} & \underline{71.6} & \underline{3.3} & 5.6 & \underline{99.2} \\
 & LongLive-RAG & 24.8 & 10.4 & \textbf{100.0} & 77.7 & 9.0 & 70.4 & 5.3 & 4.2 & \underline{99.2} \\
\rowcolor{black!6} & SedimentKV & \textbf{28.1} & \textbf{3.5} & \textbf{100.0} & \textbf{81.4} & \textbf{1.7} & \textbf{72.6} & \textbf{1.9} & 8.1 & \textbf{99.3} \\
\midrule
Wan2.2 & Sink+FIFO & 34.9 & 49.0 & 92.9 & 75.1 & 17.9 & 57.7 & 10.9 & 31.8 & 99.2 \\
 & Deep Forcing & 33.2 & 61.4 & 67.3 & 59.5 & 26.3 & 43.8 & 35.6 & 55.3 & 98.4 \\
 & Uniform reservoir & \underline{45.5} & \underline{27.7} & \underline{98.4} & \underline{83.3} & \underline{5.7} & \underline{60.4} & \underline{5.5} & 17.4 & \underline{99.3} \\
\rowcolor{black!6} & SedimentKV & \textbf{54.9} & \textbf{11.2} & \textbf{99.7} & \textbf{87.1} & \textbf{1.6} & \textbf{61.5} & \textbf{3.1} & 16.4 & \textbf{99.5} \\
\midrule
HY-World 1.5 & Sink+FIFO & 52.3 & 39.1 & \textbf{97.1} & 79.7 & 18.5 & 68.8 & \underline{6.5} & 1.9 & \underline{99.5} \\
 & Deep Forcing & 52.7 & 48.7 & 93.1 & 77.1 & 23.5 & 68.8 & 6.7 & 5.4 & 99.3 \\
 & Uniform reservoir & \underline{59.5} & \underline{30.7} & 94.8 & \underline{85.7} & \underline{10.3} & \textbf{70.7} & \textbf{3.5} & 4.4 & \underline{99.5} \\
\rowcolor{black!6} & SedimentKV & \textbf{62.2} & \textbf{22.4} & \underline{96.5} & \textbf{88.0} & \textbf{8.3} & \underline{70.6} & \textbf{3.5} & 4.7 & \textbf{99.6} \\
\bottomrule
\end{tabular}%
}
\end{table}

\subsection{Prompt-aligned motion and Dynamic Degree diagnostics}
\label{app:i2v-dynamics}

\paragraph{Consistent generation with prompt-aligned motion.}
SedimentKV improves long-horizon consistency while maintaining instruction
following and smooth motion. We assess motion through phase-aligned IF,
Motion Smoothness, and representative videos, with Dynamic Degree
providing a complementary diagnostic.

\paragraph{I2V actions follow the active instruction.}
Within each backbone, all policies share identical inputs.
Our prompt-switch IF evaluation scores each instruction phase against its
corresponding prompt, considering whether the requested action is performed
and its goal achieved. Under the official rubric, scores range from action
error (0--1) to goal-directed progress (2) and precise goal achievement (3).
SedimentKV's prompt-switch IF is 2.98/3, tied for highest on
daVinci-MagiHuman (main Table~\ref{tab:main-long-horizon-prompt}).
This prompt-relative assessment follows DEVIL \hyperlink{suppref:devil2024}{[49]},
which evaluates dynamics controllability and quality across requested motion levels.
Qualitative visual inspection of representative I2V examples shows that
SedimentKV produces plausible, prompt-consistent motion.

\paragraph{T2V preserves motion alongside long-range consistency.}
The 128 MovieGenBench prompts include substantial camera and full-body motion,
such as orbiting, tracking, running, and cycling. At 240s, SedimentKV achieves
the highest cross-clip subject and background consistency, together with
Motion Smoothness of 98.19 (main Table~\ref{tab:t2v-main-128}) and IF of 2.84/3
(main Table~\ref{tab:t2v-longrange-cost}). Its Dynamic Degree of 56.26 remains in the same
range as competing methods (53.24--66.69); the 60s prefix is likewise 53.49
versus 50.79--61.21 (Table~\ref{tab:app-t2v-quality}). These results indicate
that the consistency gains accompany sustained motion under large-displacement
instructions.

\paragraph{Dynamic Degree describes flow activity.}
RAFT~\citep{teed2020raft} estimates full-frame optical flow; each sampled
pair's score averages the largest 5\% of flow magnitudes:
\begin{equation}
  s_t = \frac{1}{|\mathcal{T}_t|}
  \sum_{p\in\mathcal{T}_t}\|f_t(p)\|_2,
\end{equation}
where $\mathcal{T}_t$ contains the top 5\% of pixels on the flow grid.
Dynamic Degree averages binary 2s-clip labels: $D=1$ if at least $K$ pairs exceed the
resolution-dependent threshold $\tau$, and $D=0$ otherwise.
It does not distinguish intended motion from artifact-induced flow, so it
serves as a descriptive diagnostic rather than a primary ranking objective.
Absolute Dynamic Degree is not directly comparable between fixed-camera, localized-action
I2V and large-displacement T2V.

\begin{figure}[!htbp]
  \centering
  \includegraphics[width=459bp]{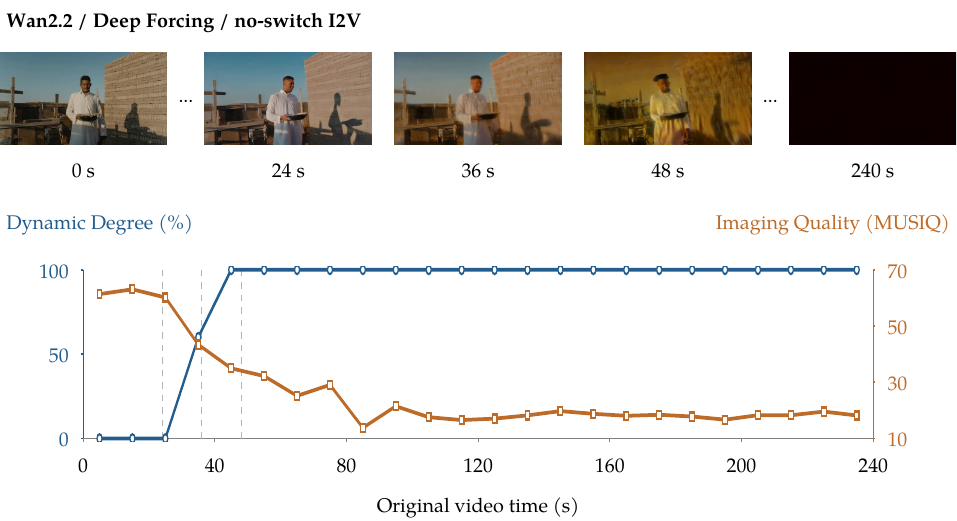}
  \caption{\textbf{Temporal evolution of Dynamic Degree and visual quality.}
  Wan2.2, Deep Forcing, no-switch I2V.
  Blue curves show Dynamic Degree (left axis, 0--100); orange curves show
  MUSIQ (right axis, 10--70). Values are averaged in nonoverlapping 10s bins,
  using the original 2s binary labels for Dynamic Degree and existing
  frame-level MUSIQ scores. Gray dashed lines mark 24s, 36s, and 48s,
  corresponding to the three central frames around the rapid rise in
  Dynamic Degree. Frames at 0s and 240s show the initial and final imagery;
  ellipses indicate omitted intervals. The frames show progressive visual
  degradation as Dynamic Degree rises and remains high.}
  \label{fig:app-dynamic-temporal-evolution}
\end{figure}

\paragraph{Artifacts can raise Dynamic Degree.}
In representative late-horizon failures, elevated Dynamic Degree co-occurs with unexpected
people, false-color bursts, ghosting, or structural fragmentation
(Figs.~\ref{fig:app-dynamic-visual-instability}
and~\ref{fig:app-dynamic-temporal-evolution}).
These cases show why Dynamic Degree alone does not establish better motion, consistent
with related observations in RIGVid \hyperlink{suppref:rigvid2026}{[50], Appendix K},
VideoScene \hyperlink{suppref:videoscene2025}{[51]}, and
AGF \hyperlink{suppref:agf2026}{[52]}.
\begin{figure}[!htbp]
  \centering
  \includegraphics[width=459bp]{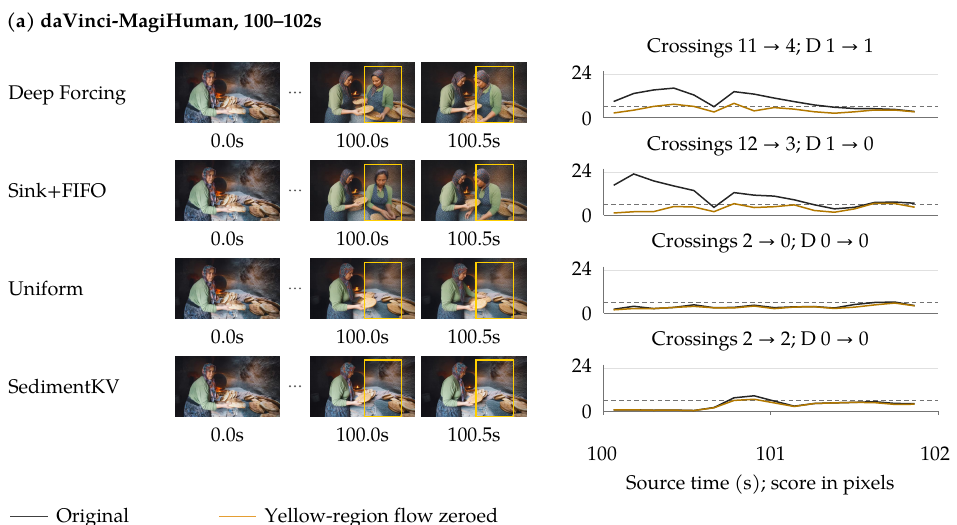}\par\vspace{5pt}
  \includegraphics[width=459bp]{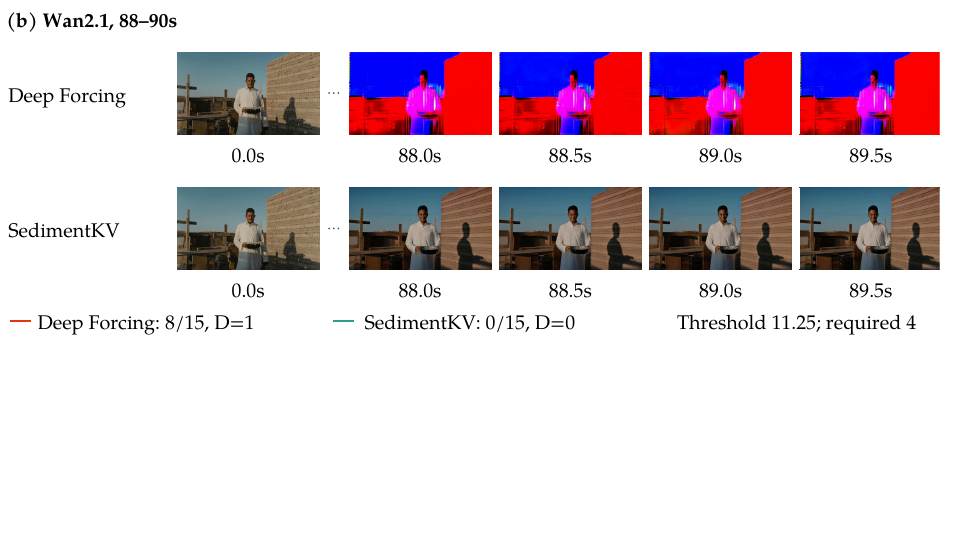}

  \caption{\textbf{Local artifacts and optical-flow scores.}
  Visual artifacts can inflate optical-flow scores. Each row starts with a
  0s reference frame; ellipses indicate omitted frames.
  (a) daVinci-MagiHuman, no-switch, 100--102s: Deep Forcing and Sink+FIFO
  introduce a second woman absent from the prompt, while Uniform and
  SedimentKV retain one woman. Yellow boxes mark the same fixed region
  across methods. The two curves compare original scores with scores
  after zeroing flow in this region and reselecting the top 5\%, without
  editing RGB frames.
  (b) Wan2.1, no-switch, 88--90s: for a stationary-camera prompt requesting
  a man holding a tray steadily, Deep Forcing exhibits false-color regions
  and abrupt color changes, while SedimentKV preserves the man and rural
  structures. Dashed lines mark score thresholds; legends report threshold
  crossings and binary labels $D$.}
  \label{fig:app-dynamic-visual-instability}
  \label{fig:app-dynamic-case17-region}
\end{figure}

\begin{figure}[!htbp]
  \ContinuedFloat
  \centering
  \includegraphics[width=459bp]{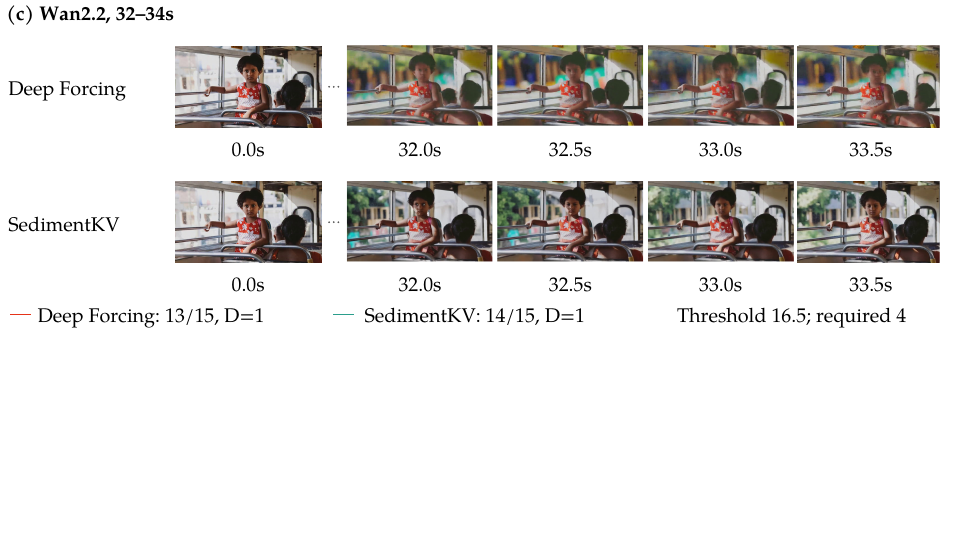}\par\smallskip
  \includegraphics[width=459bp]{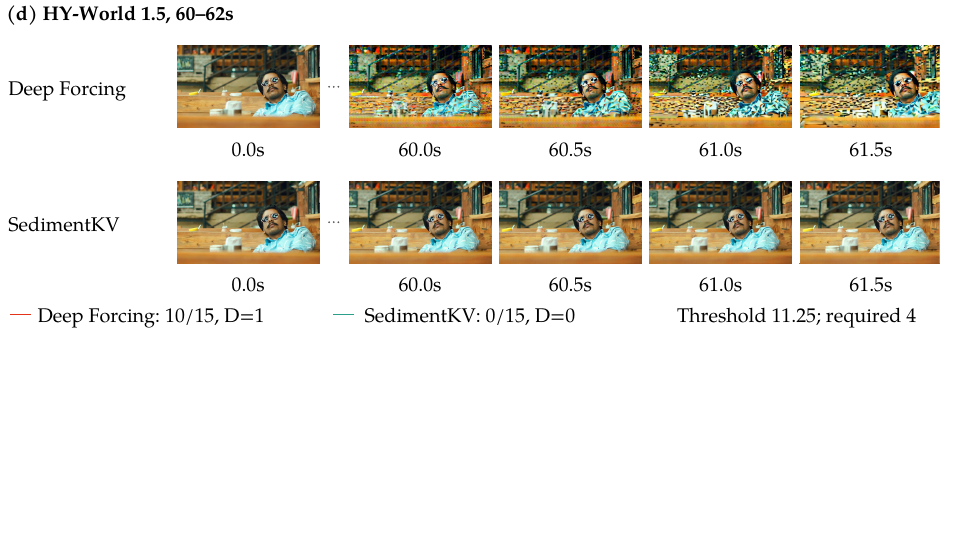}
  \caption{\textbf{Local artifacts and optical-flow scores (continued).}
  Representative late-horizon degradations under failing policies.
  Each row starts with its 0s frame; ellipses indicate omitted intermediate frames.
  (c) Wan2.2, no-switch, 32--34s: Deep Forcing exhibits ghosting and larger flow excursions;
  SedimentKV preserves coherent structure and subject motion, although both
  clips receive $D=1$. (d) HY-World 1.5, no-switch, 60--62s: Deep Forcing exhibits
  fragmented background structure and degraded subject appearance,
  while SedimentKV preserves the man and surrounding scene.
  Their original dynamic labels are $D=1$ and $D=0$, respectively.
  Curves, thresholds, crossing counts, and labels use the same original 2s
  clips. Scores are in pixels on each evaluator's flow grid, with
  resolution-scaled thresholds. Tables average clip labels as in Appendix~\ref{app:metrics}.}
  \label{fig:app-dynamic-visual-instability-wan22-hy}
\end{figure}
\subsection{Instruction following and comparison settings}
\label{app:i2v-comparison-settings}
Prompt-switch IF is reported in the main Table~\ref{tab:main-long-horizon-prompt}.
Prompt-switch results score each frozen
instruction phase, average retention seeds within each phase, then phases within case, and then
average the 39 cases.

\paragraph{Matched cache geometry and design rationale.}
Appendix~\ref{app:t2v-settings} retains official cache layouts for end-to-end
T2V comparison. The I2V main comparison
(Section~\ref{sec:five-strategy-comparison}) and budget scaling
(Section~\ref{sec:reservoir-budget-scaling}) instead fix both the total active
budget $B$ and the sink/middle/recent capacities within each backbone,
separating history selection from budget and window-partition effects.
The main budgets are $B=60,45,45,30$ for daVinci-MagiHuman, Wan2.1, Wan2.2,
and HY-World 1.5, respectively.
Sink+FIFO uses $(S,M,R)=(1,0,B-1)$.
Deep Forcing, LongLive-RAG (Wan2.1 only), Uniform Reservoir, and SedimentKV
share $(S,M,R)=(1,B-6,5)$, giving middle capacities of $54,39,39,24$.
The budget-scaling policies retain these partitions at every evaluated $B$
in Table~\ref{tab:backbone-cache-settings}.

\paragraph{Baseline implementations.}
Under the matched cache geometry, Deep Forcing selects middle-history slots
using attention-based Participative Compression, while
LongLive-RAG~\citep{longliverag2026} uses its released Wan2.1 latent-space
retrieval encoder with the generator frozen. Uniform Reservoir applies
Algorithm R; SedimentKV applies early-time-weighted reservoir sampling with
\(\alpha=1\) to the same candidate stream.

\section{Controlled history interventions}
\label{app:uniform-history-contamination}

\begin{figure}[!htbp]
  \centering
  \includegraphics[width=459.0bp]{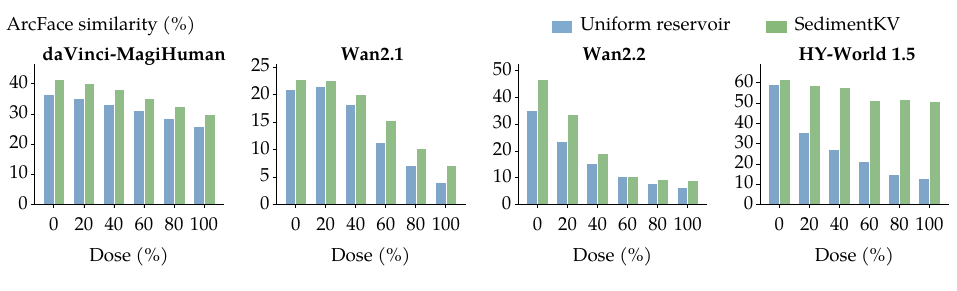}
  \caption{Effect of the face swap history intervention on later identity
  similarity (missing faces assigned zero) across corruption doses.
  Dose is the percentage of eligible middle-KV slots perturbed.}
  \label{fig:history-contamination-face-swap-quant}
\end{figure}

\begin{figure}[!htbp]
  \centering
  \includegraphics[width=459.0bp]{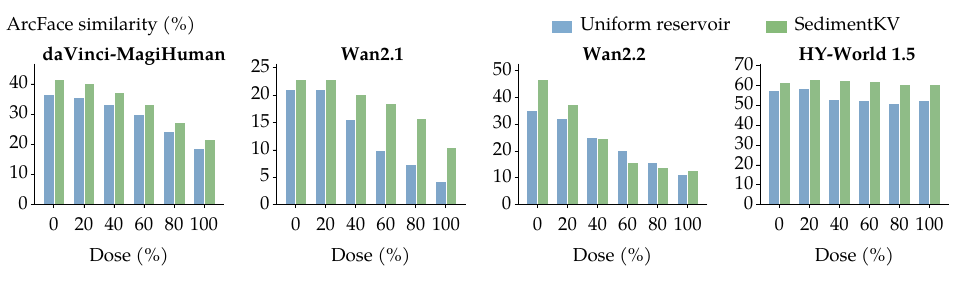}
  \caption{Effect of the horizontal strip history intervention on later identity
  similarity (missing faces assigned zero) across corruption doses.
  Dose is the percentage of eligible middle-KV slots perturbed.}
  \label{fig:history-contamination-hstrip-quant}
\end{figure}

Each intervention has a matched control with the same initial frame, prompt
sequence, generation seed, and duration. Corruption doses run from 0\% to
100\% in 20-point steps, using nested subsets of middle-history latent states.
The sink, recent window, current block, and unselected states remain unchanged.
Figures~\ref{fig:history-contamination-face-swap-quant}
and~\ref{fig:history-contamination-hstrip-quant} use full-video ArcFace
similarity with missing target faces assigned zero, jointly reflecting identity
and face coverage; this differs from the valid-face-only FaceSim in
Appendix~\ref{app:metrics}.

\subsection{Face swap intervention}

The face swap intervention inserts identity-related content from another case
into the selected middle-history states and recomputes their KV entries.

\subsection{Horizontal strip intervention}

The horizontal strip intervention permutes five fixed full-width bands in
selected latent states from middle history before their KV entries are recomputed.

\section{Action sequences and visual-similarity probes}
\label{app:sequence-similarity}
\label{app:additional-results}

\subsection{Sequential Action Queries and Source Masking}
\label{app:sequence-prompt-statistics}
From the shared prefix in Appendix~\ref{app:input-action-sequence},
\emph{Same action} names the source action again; \emph{``Same as before''}
requests repetition without naming it; \emph{Different action} names another
action; and \emph{No action} requests a neutral pose. Source Mask hides only
the source-action segment's video KV during query generation. The reset,
other history, current video keys, text, and daVinci audio remain visible.
\begin{table}[!htbp]
\centering
\caption{\textbf{Action outcomes under source masking and references to the earlier action.} The left result column uses the Same action query with Source Mask; the right uses the ``Same as before'' query under native Full KV.}
\label{tab:sequence-action-outcomes}
\small
\setlength{\tabcolsep}{3pt}
\begin{tabular*}{\columnwidth}{@{\extracolsep{\fill}}lcc@{}}
\toprule
Backbone & \shortstack{Action retained\\after Source Mask} & \shortstack{Action completed under\\``Same as before''}\\
\midrule
daVinci & 22/22 & 0/22\\
Wan2.1 & 11/11 & 0/11\\
Wan2.2 & 23/23 & 0/23\\
\bottomrule
\end{tabular*}
\end{table}

Action completion requires a recognizable target action within the query
window.
Human blind evaluation confirms 56/56 completions with Same action/Source Mask
and 0/56 with ``Same as before''/Full KV
(Table~\ref{tab:sequence-action-outcomes}).

Source-segment attention is measured as the fraction of attention over all visible video keys assigned to the source-action segment, including current video keys in the denominator. For each history, measurements are averaged over attention heads and all spatial queries, then equally across layers; means and sample SD are subsequently computed across histories.

\begin{table}[!htbp]
\centering
\caption{Offline history selection under matched budgets. ID and Age use Sink+FIFO-generated trajectories; the final column uses SedimentKV-generated trajectories. ID is selected-frame ArcFace similarity with missing faces assigned zero. Age is normalized temporal age; larger values indicate earlier references. Values are means over 39 cases. Bold/underline denote the best/second-best ID within each backbone; ties share formatting. Age is descriptive.}
\label{tab:similarity-selection-full}
\FitTable{%
\begin{tabular}{llrrr}
\toprule
Backbone & Selection rule & ID$\uparrow$ & Age & \shortstack{ID on SedimentKV\\trajectories$\uparrow$}\\
\midrule
daVinci-MagiHuman & Current-frame similarity & 0.162 & 0.186 & 0.425\\
 & Uniform sampling & \underline{0.208} & 0.497 & \underline{0.429}\\
 & Temporal weighting & \textbf{0.332} & 0.780 & \textbf{0.446}\\
\midrule
Wan2.1 & Current-frame similarity & 0.052 & 0.074 & 0.259\\
 & Uniform sampling & \underline{0.126} & 0.499 & \underline{0.267}\\
 & Temporal weighting & \textbf{0.225} & 0.777 & \textbf{0.286}\\
\midrule
Wan2.2 & Current-frame similarity & 0.055 & 0.042 & 0.425\\
 & Uniform sampling & \underline{0.199} & 0.502 & \underline{0.473}\\
 & Temporal weighting & \textbf{0.434} & 0.794 & \textbf{0.559}\\
\midrule
HY-World 1.5 & Current-frame similarity & 0.225 & 0.071 & 0.424\\
 & Uniform sampling & \underline{0.442} & 0.496 & \underline{0.557}\\
 & Temporal weighting & \textbf{0.620} & 0.782 & \textbf{0.665}\\
\bottomrule
\end{tabular}%
}
\end{table}

\begin{table}[!htbp]
\centering\small
\caption{T2V visual results at 60s on 128 prompts ($\times100$). Results average prompts equally; SedimentKV uses retention seed 0. Only Subject/Background Consistency use official slow--fast fusion. Bold/underline: best/second-best distinct displayed values; ties share formatting. Dynamic Degree is descriptive and unranked.}
\label{tab:app-t2v-quality}
\def\AppTTwoVQualityRows{
\toprule
Method & \shortstack{Subject\\Consistency$\uparrow$} & \shortstack{Background\\Consistency$\uparrow$} & \shortstack{Aesthetic\\Quality$\uparrow$} & \shortstack{Imaging\\Quality$\uparrow$} & \shortstack{Motion\\Smoothness$\uparrow$} & \shortstack{Dynamic\\Degree} & Subject$_{c2c}\uparrow$ & Background$_{c2c}\uparrow$ \\
\midrule
Deep Forcing & 97.11 & 96.56 & 63.09 & 69.87 & 98.06 & 60.13 & 80.59 & 84.58 \\
MemRoPE & 97.33 & 96.60 & 61.63 & 69.97 & 98.24 & 53.02 & 79.65 & 84.25 \\
Relax Forcing & 97.11 & 96.46 & \underline{63.12} & 70.18 & 97.78 & 61.21 & \underline{81.21} & 84.67 \\
LongLive-RAG & \textbf{97.54} & \underline{96.70} & 62.62 & \underline{70.45} & \underline{98.27} & 50.79 & 80.90 & 84.49 \\
TetherCache & 97.10 & 96.55 & 62.83 & 69.82 & 98.02 & 59.35 & 80.86 & \underline{84.95} \\
\rowcolor{black!6} SedimentKV & \underline{97.53} & \textbf{96.79} & \textbf{63.43} & \textbf{70.51} & \textbf{98.28} & 53.49 & \textbf{83.61} & \textbf{86.73} \\
\bottomrule
}
\FitTable{%
\begin{tabular}{lcccccccc}\AppTTwoVQualityRows\end{tabular}%
}
\end{table}
\begin{table}[!htbp]
\begin{minipage}[t]{0.485\textwidth}
\centering\small
\caption{T2V semantic alignment and instruction following at 60s on 128 prompts. Overall Consistency uses official ViCLIP scores ($\times100$); IF uses WorldModelBench ratings (0--3). Results average prompts equally; SedimentKV uses retention seed 0. Bold/underline: best/second-best distinct displayed values; ties share formatting.}
\label{tab:app-t2v-long}
\def\AppTTwoVLongRows{
\toprule
Method & \shortstack{Overall\\Consistency$\uparrow$} & IF$\uparrow$ \\
\midrule
Deep Forcing & 24.22 & \textbf{2.88} \\
MemRoPE & 24.13 & 2.84 \\
Relax Forcing & \textbf{24.67} & 2.86 \\
LongLive-RAG & 24.07 & \underline{2.87} \\
TetherCache & 24.46 & 2.83 \\
\rowcolor{black!6} SedimentKV & \underline{24.60} & 2.85 \\
\bottomrule
}
\FitTable{%
\begin{tabular}{lcc}\AppTTwoVLongRows\end{tabular}%
}
\end{minipage}\hfill
\begin{minipage}[t]{0.485\textwidth}
\centering\small
\caption{Mean T2V core generation throughput and peak GPU memory for fixed-prompt 240s runs on an H100 after warm-up. Values average three measurements; SedimentKV uses retention seed 0. Allocated/reserved memory are in GiB. LongLive-RAG additionally maintains an expanding CPU archive. Bold/underline: best/second-best distinct displayed values; ties share formatting.}
\label{tab:app-t2v-cost}
\def\AppTTwoVCostRows{
\toprule
Method & Core FPS$\uparrow$ & \shortstack{Allocated\\GiB$\downarrow$} & \shortstack{Reserved\\GiB$\downarrow$} \\
\midrule
Deep Forcing & 17.53 & 10.36 & \underline{10.82} \\
MemRoPE & \underline{18.65} & 12.89 & 14.74 \\
Relax Forcing & \textbf{22.48} & 35.88 & 36.48 \\
LongLive-RAG & 5.36 & \textbf{7.89} & \textbf{8.76} \\
TetherCache & 8.66 & 21.00 & 23.24 \\
\rowcolor{black!6} SedimentKV & 16.04 & \underline{9.72} & 12.14 \\
\bottomrule
}
\FitTable{%
\begin{tabular}{lccc}\AppTTwoVCostRows\end{tabular}%
}
\end{minipage}
\end{table}
\subsection{Offline visual-similarity probes}
\label{app:visual-similarity-probes}
We use fixed no-switch trajectories from 39 cases per backbone, separately
for sink-plus-recent and SedimentKV (retention seed 0) histories. This holds the
candidate history fixed across selection rules. Frames are sampled once per
second, resized and center-cropped to 224 pixels, and encoded with normalized
DINO ViT-B/16 CLS features. The query is the latest observed, already
generated frame at time \(t\), used to select history for subsequent
generation. Candidates are sampled seconds \(1,\ldots,t-2\), excluding
the initial frame and immediate recent context. Query times are
60, 80, \ldots, 240 seconds for daVinci-MagiHuman and the Wan backbones,
and 30, 40, \ldots, 120 seconds for HY-World 1.5.

Selection budgets are 9, 10, 6, and 4 sampled frames for daVinci-MagiHuman,
Wan2.1, Wan2.2, and HY-World 1.5, respectively. All rules use the same
budget within a backbone. We compare top-\(k\) DINO cosine similarity
to the current frame,
SedimentKV sampling (\(\alpha=1\)), and uniform sampling.
The sampling rules average 32 seeds on fixed RGB trajectories, without
running a latent retriever or generating new cache-conditioned rollouts.

Selected-frame identity is ArcFace similarity to the initial frame, with
missing faces assigned zero. Relative age is \((t-i)/t\) for a selected
frame at time \(i\), so larger values indicate earlier references.
We first average query times within each case and then average 39 cases.
Table~\ref{tab:similarity-selection-full} reports identity and reference age.
Current-frame similarity selects lower-identity references than temporal
weighting on both trajectory sources across all four backbones.

\paragraph{Actual retained-history diagnostic.}
We also inspect the historical frames selected in the controlled Wan2.1
LongLive-RAG, which uses the released latent retrieval encoder.
This is distinct from the DINO probe. Actual selection logs are aligned
with per-second ArcFace curves over 120--200 seconds. We average within
case and then over 39 cases; SedimentKV averages six retention seeds.
Retained-reference identity is 0.063 for LongLive-RAG and
0.291 for SedimentKV with missing faces assigned zero. Restricting to detected faces
gives 0.077 and 0.291, with face coverage 0.726 and 1.000.
For LongLive-RAG, from the early window (30--60s) to the late window (120--200s), mean retriever cosine similarity to the query state increases from 0.836 to 0.890 while retained-reference normalized age drops from 0.302 to 0.105, missing-zero ArcFace identity drops from 0.238 to 0.063, face-detection coverage drops from 1.000 to 0.726, and MUSIQ quality drops from 0.697 to 0.512.
These observations describe the caches on each policy's own generated
trajectory; the fixed-history probe above isolates selection on a common
candidate set.

\section{Additional T2V results and temporal weighting}
\label{app:complete-comparisons}

\subsection{Complete T2V results and cost}
\label{app:t2v-settings}
Table~\ref{tab:app-t2v-quality} reports 60s visual results, and
Table~\ref{tab:app-t2v-long} reports 60s semantic and instruction-following
results; Table~\ref{tab:app-t2v-cost} reports 240s generation costs. The 240s visual and semantic results
appear in main-paper Tables~\ref{tab:t2v-main-128}
and~\ref{tab:t2v-longrange-cost}. Overall Consistency uses
ViCLIP~\citep{wang2024internvid}.
SedimentKV uses retention seed 0 on the same 128 prompts, with the generation
seed, model weights, and cache configuration fixed; 60s results use prefixes
of the same 240s videos. It achieves the highest mean on six of the seven
ranked visual metrics at 60s.

T2V baselines couple history selection with multi-frame deep sinks, EMA states,
persistent cache pools, or small retrieval windows. We retain each baseline's
paper or official-code cache preset under a shared generator, 128 prompts,
generation seed, and evaluation protocol to compare end-to-end performance
with its native design intact; Table~\ref{tab:app-t2v-cost} reports throughput
and GPU memory. This system-level comparison complements the I2V controls in
Appendix~\ref{app:i2v-comparison-settings}, which fix both $B$ and $(S,M,R)$
to isolate history selection. SedimentKV's implementation
settings are specified in Section~\ref{sec:t2v-comparison}.

\paragraph{Baseline KV-cache configurations.}
Deep Forcing uses its released sink-10 preset, a post-selection budget of
16 latent frames, a four-frame recent window, and a physical capacity of
21 latent-frame KV slots.
MemRoPE follows its released memrope\_240s.yaml configuration: three sink frames, one long-term
EMA state, one short-term EMA state, four recent frames, and the current
three-frame chunk, for a 12-frame active cache; the EMA rates are 0.01 and 0.1.
Relax Forcing follows its released configuration with a 120-frame persistent
cache and selects
two sink frames, one historical frame, one tail frame, and the current
three-frame chunk for attention, using four historical candidates and a
redundancy weight of 2.
LongLive-RAG uses the released latent-memory configuration with a 12-frame
active cache, one sink frame, six retrieved memory frames, and a recency
exclusion of five latent frames as implemented in the released code, together
with its pretrained retrieval encoder.
These method-specific cache configurations are retained while generator weights,
prompts, generation seed, and evaluation are shared across methods.

\paragraph{TetherCache configuration.}
Following Section~5.1 and Appendix~A.3 of TetherCache~\citep{tethercache2026},
we use \(\alpha=0.35\) and the TAME strength \(\tau=0.6\), with
\(K=21\), \(S=3\), \(R=4\), and \(M=K-S-R=14\).
GRAB and TAME are enabled, and the score temperature is 1.

Table~\ref{tab:app-t2v-cost} reports mean fixed-prompt 240s generation costs:
All methods average three runs; SedimentKV uses retention seed 0. LongLive-RAG's expanding CPU history archive is
additional to its reported GPU memory.

\subsection{Temporal weight ablation}
\label{app:cache-weight-ablations}

On ten prompts, we evaluate VBench's official seven-dimension weighted
Quality Score~\citep{huang2023vbench} ($\times100$).
We fix $S=1$, $M=12$, $R=3$, and a 16-frame
attention budget, and compare $\alpha\in\{-1,0,1\}$, corresponding to a
preference for later history, no temporal bias, and a preference for earlier
history. Their VBench Quality Scores are 82.64, 83.05, and 84.28 at 60s, and
81.77, 82.91, and 84.31 at 240s, respectively. The early-history bias achieves
the highest score at both durations, improving over the unbiased and
late-history variants by 1.41 and 2.54 points at 240s.
\par

\makeatletter
\@ifundefined{FloatBarrier}{
  \def\@fb@botlist{\@botlist}
  \def\@fb@topbarrier{\suppressfloats[t]}
  \def\FloatBarrier{\par\begingroup\let\@elt\relax
    \edef\@tempa{\@fb@botlist\@deferlist\@dbldeferlist}
    \ifx\@tempa\@empty\else
      \ifx\@fltovf\relax
        \if@firstcolumn\clearpage\else\null\newpage\FloatBarrier\fi
      \else\newpage\let\@fltovf\relax\FloatBarrier\fi
    \fi\endgroup\@fb@topbarrier}
}{}
\makeatother


\bigskip
\begingroup\small
\begin{thebibliography}{52}
\providecommand{\natexlab}[1]{#1}
\providecommand{\url}[1]{\texttt{#1}}
\expandafter\ifx\csname urlstyle\endcsname\relax
  \providecommand{\doi}[1]{doi: #1}\else
  \providecommand{\doi}{doi: \begingroup \urlstyle{rm}\Url}\fi

\bibitem[Caron et~al.(2021)Caron, Touvron, Misra, J\'egou, Mairal, Bojanowski,
  and Joulin]{caron2021dino}
Mathilde Caron, Hugo Touvron, Ishan Misra, Herv\'e J\'egou, Julien Mairal,
  Piotr Bojanowski, and Armand Joulin.
\newblock Emerging properties in self-supervised vision transformers.
\newblock In \emph{Proceedings of the IEEE/CVF International Conference on
  Computer Vision (ICCV)}, pages 9650--9660, 2021.

\bibitem[Chen et~al.(2026{\natexlab{a}})Chen, Wei, Sun, Shen, Nie, Zou, Zhang,
  Yang, and Chen]{contextforcing2026}
Shuo Chen, Cong Wei, Sun Sun, Tiancheng Shen, Ping Nie, Kai Zou, Ge Zhang,
  Ming-Hsuan Yang, and Wenhu Chen.
\newblock Context forcing: Consistent autoregressive video generation with long
  context.
\newblock In \emph{Proceedings of the 43rd International Conference on Machine
  Learning}, pages 17329--17343. PMLR, 2026{\natexlab{a}}.

\bibitem[Chen et~al.(2026{\natexlab{b}})Chen, Wang, Huang, Yang, Zhang, Xiao,
  Chu, Mao, Hu, Liu, Zhao, Mao, Chen, Xie, Qi, and Han]{longlive22026}
Yukang Chen, Luozhou Wang, Wei Huang, Shuai Yang, Bohan Zhang, Yicheng Xiao,
  Ruihang Chu, Weian Mao, Qixin Hu, Shaoteng Liu, Yuyang Zhao, Huizi Mao,
  Ying-Cong Chen, Enze Xie, Xiaojuan Qi, and Song Han.
\newblock Longlive-2.0: An nvfp4 parallel infrastructure for long video
  generation, 2026{\natexlab{b}}.

\bibitem[Cui et~al.(2026)Cui, Wu, Li, Yang, Li, Wang, Bai, Ban, and
  Hsieh]{lol2026}
Justin Cui, Jie Wu, Ming Li, Tao Yang, Xiaojie Li, Rui Wang, Andrew Bai,
  Yuanhao Ban, and Cho-Jui Hsieh.
\newblock Lol: Longer than longer, scaling video generation to hour.
\newblock In \emph{Proceedings of the IEEE/CVF Conference on Computer Vision
  and Pattern Recognition (CVPR)}, pages 38132--38142, 2026.

\bibitem[Deng et~al.(2019)Deng, Guo, Xue, and Zafeiriou]{deng2019arcface}
Jiankang Deng, Jia Guo, Niannan Xue, and Stefanos Zafeiriou.
\newblock Arcface: Additive angular margin loss for deep face recognition.
\newblock In \emph{Proceedings of the IEEE/CVF Conference on Computer Vision
  and Pattern Recognition (CVPR)}, 2019.

\bibitem[Efraimidis and Spirakis(2006)]{efraimidis2006weighted}
Pavlos~S. Efraimidis and Paul~G. Spirakis.
\newblock Weighted random sampling with a reservoir.
\newblock \emph{Information Processing Letters}, 97\penalty0 (5):\penalty0
  181--185, 2006.

\bibitem[Fang et~al.(2020)Fang, Zhu, Zeng, Ma, and Wang]{fang2020spaq}
Yuming Fang, Hanwei Zhu, Yan Zeng, Kede Ma, and Zhou Wang.
\newblock Perceptual quality assessment of smartphone photography.
\newblock In \emph{Proceedings of the IEEE/CVF Conference on Computer Vision
  and Pattern Recognition (CVPR)}, 2020.

\bibitem[Fu et~al.(2023)Fu, Tamir, Sundaram, Chai, Zhang, Dekel, and
  Isola]{dreamsim2023}
Stephanie Fu, Netanel Tamir, Shobhita Sundaram, Lucy Chai, Richard Zhang, Tali
  Dekel, and Phillip Isola.
\newblock Dreamsim: Learning new dimensions of human visual similarity using
  synthetic data.
\newblock In \emph{Advances in Neural Information Processing Systems}, pages
  50742--50768. Curran Associates, Inc., 2023.

\bibitem[Gao et~al.(2025)Gao, Shi, Zhang, Wang, Xiao, and Chen]{ca2vdm2025}
Kaifeng Gao, Jiaxin Shi, Hanwang Zhang, Chunping Wang, Jun Xiao, and Long Chen.
\newblock Ca2-{VDM}: Efficient autoregressive video diffusion model with causal
  generation and cache sharing.
\newblock In \emph{Proceedings of the 42nd International Conference on Machine
  Learning}, pages 18550--18565. PMLR, 2025.

\bibitem[Hu et~al.(2026)Hu, Yang, Huang, Han, and Chen]{longliverag2026}
Qixin Hu, Shuai Yang, Wei Huang, Song Han, and Yukang Chen.
\newblock Longlive-rag: A general retrieval-augmented framework for long video
  generation, 2026.

\bibitem[Huang et~al.(2025)Huang, Li, He, Zhou, and Shechtman]{selfforcing2025}
Xun Huang, Zhengqi Li, Guande He, Mingyuan Zhou, and Eli Shechtman.
\newblock Self forcing: Bridging the train-test gap in autoregressive video
  diffusion.
\newblock In \emph{Advances in Neural Information Processing Systems}, pages
  167283--167308. Curran Associates, Inc., 2025.

\bibitem[Huang et~al.(2024)Huang, He, Yu, Zhang, Si, Jiang, Zhang, Wu, Jin,
  Chanpaisit, Wang, Chen, Wang, Lin, Qiao, and Liu]{huang2023vbench}
Ziqi Huang, Yinan He, Jiashuo Yu, Fan Zhang, Chenyang Si, Yuming Jiang, Yuanhan
  Zhang, Tianxing Wu, Qingyang Jin, Nattapol Chanpaisit, Yaohui Wang, Xinyuan
  Chen, Limin Wang, Dahua Lin, Yu Qiao, and Ziwei Liu.
\newblock Vbench: Comprehensive benchmark suite for video generative models.
\newblock In \emph{Proceedings of the IEEE/CVF Conference on Computer Vision
  and Pattern Recognition (CVPR)}, pages 21807--21818, 2024.

\bibitem[Huang et~al.(2026)Huang, Zhang, Xu, He, Yu, Dong, Ma, Chanpaisit, Si,
  Jiang, Wang, Chen, Chen, Wang, Lin, Qiao, and Liu]{huang2025vbenchpp}
Ziqi Huang, Fan Zhang, Xiaojie Xu, Yinan He, Jiashuo Yu, Ziyue Dong, Qianli Ma,
  Nattapol Chanpaisit, Chenyang Si, Yuming Jiang, Yaohui Wang, Xinyuan Chen,
  Ying-Cong Chen, Limin Wang, Dahua Lin, Yu Qiao, and Ziwei Liu.
\newblock Vbench++: Comprehensive and versatile benchmark suite for video
  generative models.
\newblock \emph{IEEE Transactions on Pattern Analysis and Machine
  Intelligence}, 48\penalty0 (3):\penalty0 3268--3285, 2026.

\bibitem[Ke et~al.(2021)Ke, Wang, Wang, Milanfar, and Yang]{ke2021musiq}
Junjie Ke, Qifei Wang, Yilin Wang, Peyman Milanfar, and Feng Yang.
\newblock Musiq: Multi-scale image quality transformer.
\newblock In \emph{Proceedings of the IEEE/CVF International Conference on
  Computer Vision (ICCV)}, pages 5148--5157, 2021.

\bibitem[Kim et~al.(2026)Kim, Hu, Kuo, and Beerel]{memrope2026}
Youngrae Kim, Qixin Hu, C.-C.~Jay Kuo, and Peter Beerel.
\newblock Memrope: Training-free infinite video generation via evolving memory
  tokens.
\newblock In \emph{Computer Vision -- ECCV 2026}, pages 244--261, Cham, 2026.
  Springer Nature Switzerland.

\bibitem[Kirillov et~al.(2023)Kirillov, Mintun, Ravi, Mao, Rolland, Gustafson,
  Xiao, Whitehead, Berg, Lo, Dollar, and Girshick]{kirillov2023sam}
Alexander Kirillov, Eric Mintun, Nikhila Ravi, Hanzi Mao, Chloe Rolland, Laura
  Gustafson, Tete Xiao, Spencer Whitehead, Alexander~C. Berg, Wan-Yen Lo, Piotr
  Dollar, and Ross Girshick.
\newblock Segment anything.
\newblock In \emph{Proceedings of the IEEE/CVF International Conference on
  Computer Vision (ICCV)}, pages 4015--4026, 2023.

\bibitem[Li et~al.(2025)Li, Fang, Chen, Yang, Cao, Wong, Luo, Wang, Yin,
  Gonzalez, Stoica, Han, and Lu]{li2025worldmodelbench}
Dacheng Li, Yunhao Fang, Yukang Chen, Shuo Yang, Shiyi Cao, Justin Wong,
  Michael Luo, Xiaolong Wang, Hongxu Yin, Joseph Gonzalez, Ion Stoica, Song
  Han, and Yao Lu.
\newblock Worldmodelbench: Judging video generation models as world models.
\newblock In \emph{Advances in Neural Information Processing Systems}. Curran
  Associates, Inc., 2025.

\bibitem[Li et~al.(2026)Li, Shah, and Shang]{packcache2026}
Kunyang Li, Mubarak Shah, and Yuzhang Shang.
\newblock Packcache: A training-free acceleration method for unified
  autoregressive video generation via compact kv-cache, 2026.

\bibitem[Li et~al.(2024)Li, Huang, Yang, Venkitesh, Locatelli, Ye, Cai, Lewis,
  and Chen]{snapkv2024}
Yuhong Li, Yingbing Huang, Bowen Yang, Bharat Venkitesh, Acyr Locatelli,
  Hanchen Ye, Tianle Cai, Patrick Lewis, and Deming Chen.
\newblock Snapkv: Llm knows what you are looking for before generation.
\newblock In \emph{Advances in Neural Information Processing Systems}, pages
  22947--22970. Curran Associates, Inc., 2024.

\bibitem[Liu et~al.(2026)Liu, Hu, Xu, Shan, and Lu]{rollingforcing2026}
Kunhao Liu, Wenbo Hu, Jiale Xu, Ying Shan, and Shijian Lu.
\newblock Rolling forcing: Autoregressive long video diffusion in real time.
\newblock In \emph{International Conference on Learning Representations}, pages
  91177--91196, 2026.

\bibitem[Liu et~al.(2025)Liu, Zeng, Ren, Li, Zhang, Yang, Jiang, Li, Yang, Su,
  Zhu, and Zhang]{liu2024groundingdino}
Shilong Liu, Zhaoyang Zeng, Tianhe Ren, Feng Li, Hao Zhang, Jie Yang, Qing
  Jiang, Chunyuan Li, Jianwei Yang, Hang Su, Jun Zhu, and Lei Zhang.
\newblock Grounding dino: Marrying dino with grounded pre-training
  for open-set object detection.
\newblock In \emph{Computer Vision -- ECCV 2024}, pages 38--55, Cham, 2025.
  Springer Nature Switzerland.

\bibitem[Liu et~al.(2023)Liu, Desai, Liao, Wang, Xie, Xu, Kyrillidis, and
  Shrivastava]{scissorhands2023}
Zichang Liu, Aditya Desai, Fangshuo Liao, Weitao Wang, Victor Xie, Zhaozhuo Xu,
  Anastasios Kyrillidis, and Anshumali Shrivastava.
\newblock Scissorhands: Exploiting the persistence of importance hypothesis for
  llm kv cache compression at test time.
\newblock In \emph{Advances in Neural Information Processing Systems}, pages
  52342--52364. Curran Associates, Inc., 2023.

\bibitem[Lu et~al.(2026)Lu, Zeng, Li, Ouyang, Wang, Cheng, Zhu, Cao, Zhang,
  Zhu, Shen, and Zhang]{rewardforcing2026}
Yunhong Lu, Yanhong Zeng, Haobo Li, Hao Ouyang, Qiuyu Wang, Ka~Leong Cheng,
  Jiapeng Zhu, Hengyuan Cao, Zhipeng Zhang, Xing Zhu, Yujun Shen, and Min
  Zhang.
\newblock Reward forcing: Efficient streaming video generation with rewarded
  distribution matching distillation.
\newblock In \emph{Proceedings of the IEEE/CVF Conference on Computer Vision
  and Pattern Recognition (CVPR)}, pages 34385--34397, 2026.

\bibitem[Mao et~al.(2026)Mao, Rui, Ying, Zheng, Li, Chi, and
  Zhang]{packforcing2026}
Xiaofeng Mao, Shaohao Rui, Kaining Ying, Bo Zheng, Chuanhao Li, Mingmin Chi,
  and Kaipeng Zhang.
\newblock Packforcing: Short video training suffices for long video sampling
  and long context inference.
\newblock In \emph{Computer Vision -- ECCV 2026}, pages 576--593, Cham, 2026.
  Springer Nature Switzerland.

\bibitem[Meng et~al.(2026)Meng, Luo, Li, Jiang, Gao, Chen, Li, and
  Zhang]{tethercache2026}
Yu Meng, Xiangyang Luo, Letian Li, Wenyuan Jiang, Chen Gao, Xinlei Chen, Yong
  Li, and Xiao-Ping Zhang.
\newblock Tethercache: Stabilizing autoregressive long-form video generation
  with gated recall and trusted alignment, 2026.

\bibitem[Oquab et~al.(2024)Oquab, Darcet, Moutakanni, Vo, Szafraniec, Khalidov,
  Fernandez, Haziza, Massa, El-Nouby, Assran, Ballas, Galuba, Howes, Huang, Li,
  Misra, Rabbat, Sharma, Synnaeve, Xu, Jegou, Mairal, Labatut, Joulin, and
  Bojanowski]{dinov2_2023}
Maxime Oquab, Timothée Darcet, Théo Moutakanni, Huy Vo, Marc Szafraniec,
  Vasil Khalidov, Pierre Fernandez, Daniel Haziza, Francisco Massa, Alaaeldin
  El-Nouby, Mahmoud Assran, Nicolas Ballas, Wojciech Galuba, Russell Howes,
  Po-Yao Huang, Shang-Wen Li, Ishan Misra, Michael Rabbat, Vasu Sharma, Gabriel
  Synnaeve, Hu Xu, Hervé Jegou, Julien Mairal, Patrick Labatut, Armand Joulin,
  and Piotr Bojanowski.
\newblock Dinov2: Learning robust visual features without supervision, 2024.

\bibitem[Oren et~al.(2024)Oren, Hassid, Yarden, Adi, and Schwartz]{tova2024}
Matanel Oren, Michael Hassid, Nir Yarden, Yossi Adi, and Roy Schwartz.
\newblock Transformers are multi-state {RNN}s.
\newblock In \emph{Proceedings of the 2024 Conference on Empirical Methods in
  Natural Language Processing}, pages 18724--18741, Miami, Florida, USA, 2024.
  Association for Computational Linguistics.

\bibitem[Polyak et~al.(2025)Polyak, Zohar, Brown, Tjandra, Sinha, Lee, Vyas,
  Shi, Ma, Chuang, Yan, Choudhary, Wang, Sethi, Pang, Ma, Misra, Hou, Wang,
  Jagadeesh, Li, Zhang, Singh, Williamson, Le, Yu, Singh, Zhang, Vajda, Duval,
  Girdhar, Sumbaly, Rambhatla, Tsai, Azadi, Datta, Chen, Bell, Ramaswamy,
  Sheynin, Bhattacharya, Motwani, Xu, Li, Hou, Hsu, Yin, Dai, Taigman, Luo,
  Liu, Wu, Zhao, Kirstain, He, He, Pumarola, Thabet, Sanakoyeu, Mallya, Guo,
  Araya, Kerr, Wood, Liu, Peng, Vengertsev, Schonfeld, Blanchard, Juefei-Xu,
  Nord, Liang, Hoffman, Kohler, Fire, Sivakumar, Chen, Yu, Gao, Georgopoulos,
  Moritz, Sampson, Li, Parmeggiani, Fine, Fowler, Petrovic, and
  Du]{polyak2024moviegen}
Adam Polyak, Amit Zohar, Andrew Brown, Andros Tjandra, Animesh Sinha, Ann Lee,
  Apoorv Vyas, Bowen Shi, Chih-Yao Ma, Ching-Yao Chuang, David Yan, Dhruv
  Choudhary, Dingkang Wang, Geet Sethi, Guan Pang, Haoyu Ma, Ishan Misra, Ji
  Hou, Jialiang Wang, Kiran Jagadeesh, Kunpeng Li, Luxin Zhang, Mannat Singh,
  Mary Williamson, Matt Le, Matthew Yu, Mitesh~Kumar Singh, Peizhao Zhang,
  Peter Vajda, Quentin Duval, Rohit Girdhar, Roshan Sumbaly, Sai~Saketh
  Rambhatla, Sam Tsai, Samaneh Azadi, Samyak Datta, Sanyuan Chen, Sean Bell,
  Sharadh Ramaswamy, Shelly Sheynin, Siddharth Bhattacharya, Simran Motwani,
  Tao Xu, Tianhe Li, Tingbo Hou, Wei-Ning Hsu, Xi Yin, Xiaoliang Dai, Yaniv
  Taigman, Yaqiao Luo, Yen-Cheng Liu, Yi-Chiao Wu, Yue Zhao, Yuval Kirstain,
  Zecheng He, Zijian He, Albert Pumarola, Ali Thabet, Artsiom Sanakoyeu, Arun
  Mallya, Baishan Guo, Boris Araya, Breena Kerr, Carleigh Wood, Ce Liu, Cen
  Peng, Dimitry Vengertsev, Edgar Schonfeld, Elliot Blanchard, Felix Juefei-Xu,
  Fraylie Nord, Jeff Liang, John Hoffman, Jonas Kohler, Kaolin Fire, Karthik
  Sivakumar, Lawrence Chen, Licheng Yu, Luya Gao, Markos Georgopoulos, Rashel
  Moritz, Sara~K. Sampson, Shikai Li, Simone Parmeggiani, Steve Fine, Tara
  Fowler, Vladan Petrovic, and Yuming Du.
\newblock Movie gen: A cast of media foundation models, 2025.

\bibitem[Radford et~al.(2021)Radford, Kim, Hallacy, Ramesh, Goh, Agarwal,
  Sastry, Askell, Mishkin, Clark, Krueger, and Sutskever]{radford2021clip}
Alec Radford, Jong~Wook Kim, Chris Hallacy, Aditya Ramesh, Gabriel Goh,
  Sandhini Agarwal, Girish Sastry, Amanda Askell, Pamela Mishkin, Jack Clark,
  Gretchen Krueger, and Ilya Sutskever.
\newblock Learning transferable visual models from natural language
  supervision.
\newblock In \emph{Proceedings of the 38th International Conference on Machine
  Learning}, pages 8748--8763. PMLR, 2021.

\bibitem[{SII-GAIR} et~al.(2026){SII-GAIR}, {Sand.ai}, Chern, Teng, Sun, Wang,
  Pan, Jia, Su, Li, Yu, Liu, Li, Ye, Hu, Wang, Qi, Chern, Bu, Wang, Xu, Zhang,
  Mi, Xu, Zhang, Zhang, Yi, Cai, Kang, Ma, Liu, Zhang, Huang, Lin, Tao, Liu,
  Zhang, Cen, Yu, Wang, Hu, Zhou, Guo, Cao, and Liu]{davincimagihuman2026}
{SII-GAIR}, {Sand.ai}, Ethan Chern, Hansi Teng, Hanwen Sun, Hao Wang, Hong Pan,
  Hongyu Jia, Jiadi Su, Jin Li, Junjie Yu, Lijie Liu, Lingzhi Li, Lyumanshan
  Ye, Min Hu, Qiangang Wang, Quanwei Qi, Steffi Chern, Tao Bu, Taoran Wang,
  Teren Xu, Tianning Zhang, Tiantian Mi, Weixian Xu, Wenqiang Zhang, Wentai
  Zhang, Xianping Yi, Xiaojie Cai, Xiaoyang Kang, Yan Ma, Yixiu Liu, Yunbo
  Zhang, Yunpeng Huang, Yutong Lin, Zewei Tao, Zhaoliang Liu, Zheng Zhang,
  Zhiyao Cen, Zhixuan Yu, Zhongshu Wang, Zhulin Hu, Zijin Zhou, Zinan Guo, Yue
  Cao, and Pengfei Liu.
\newblock Speed by simplicity: A single-stream architecture for fast
  audio-video generative foundation model, 2026.

\bibitem[Sun et~al.(2026)Sun, Zhang, Wang, Wu, Wang, Wang, Wang, Zhang, Wang,
  and Guo]{worldplay2025}
Wenqiang Sun, Haiyu Zhang, Haoyuan Wang, Junta Wu, Zehan Wang, Zhenwei Wang,
  Yunhong Wang, Jun Zhang, Tengfei Wang, and Chunchao Guo.
\newblock {W}orld{P}lay: Towards long-term geometric consistency for real-time
  interactive world modeling.
\newblock In \emph{Proceedings of the 43rd International Conference on Machine
  Learning}, pages 117501--117523. PMLR, 2026.

\bibitem[{Team Wan} et~al.(2025){Team Wan}, Wang, Ai, Wen, Mao, Xie, Chen, Yu,
  Zhao, Yang, Zeng, Wang, Zhang, Zhou, Wang, Chen, Zhu, Zhao, Yan, Huang, Feng,
  Zhang, Li, Wu, Chu, Feng, Zhang, Sun, Fang, Wang, Gui, Weng, Shen, Lin, Wang,
  Wang, Zhou, Wang, Shen, Yu, Shi, Huang, Xu, Kou, Lv, Li, Liu, Wang, Zhang,
  Huang, Li, Wu, Liu, Pan, Zheng, Hong, Shi, Feng, Jiang, Han, Wu, and
  Liu]{wan2025}
{Team Wan}, Ang Wang, Baole Ai, Bin Wen, Chaojie Mao, Chen-Wei Xie, Di Chen,
  Feiwu Yu, Haiming Zhao, Jianxiao Yang, Jianyuan Zeng, Jiayu Wang, Jingfeng
  Zhang, Jingren Zhou, Jinkai Wang, Jixuan Chen, Kai Zhu, Kang Zhao, Keyu Yan,
  Lianghua Huang, Mengyang Feng, Ningyi Zhang, Pandeng Li, Pingyu Wu, Ruihang
  Chu, Ruili Feng, Shiwei Zhang, Siyang Sun, Tao Fang, Tianxing Wang, Tianyi
  Gui, Tingyu Weng, Tong Shen, Wei Lin, Wei Wang, Wei Wang, Wenmeng Zhou, Wente
  Wang, Wenting Shen, Wenyuan Yu, Xianzhong Shi, Xiaoming Huang, Xin Xu, Yan
  Kou, Yangyu Lv, Yifei Li, Yijing Liu, Yiming Wang, Yingya Zhang, Yitong
  Huang, Yong Li, You Wu, Yu Liu, Yulin Pan, Yun Zheng, Yuntao Hong, Yupeng
  Shi, Yutong Feng, Zeyinzi Jiang, Zhen Han, Zhi-Fan Wu, and Ziyu Liu.
\newblock Wan: Open and advanced large-scale video generative models, 2025.

\bibitem[Teed and Deng(2020)]{teed2020raft}
Zachary Teed and Jia Deng.
\newblock Raft: Recurrent all-pairs field transforms for optical flow.
\newblock In \emph{Computer Vision -- ECCV 2020}, pages 402--419, Cham, 2020.
  Springer International Publishing.

\bibitem[{Tencent Hunyuan Foundation Model Team}(2025)]{hunyuanvideo15_2025}
{Tencent Hunyuan Foundation Model Team}.
\newblock Hunyuanvideo 1.5 technical report, 2025.

\bibitem[Vitter(1985)]{vitter1985random}
Jeffrey~S. Vitter.
\newblock Random sampling with a reservoir.
\newblock \emph{ACM Trans. Math. Softw.}, 11\penalty0 (1):\penalty0 37–57,
  1985.

\bibitem[Wang et~al.(2026)Wang, Zhang, Li, Tan, Pang, Du, Sun, and
  Yang]{wang2026errorarvdm}
Jing Wang, Fengzhuo Zhang, Xiaoli Li, Vincent Y.~F. Tan, Tianyu Pang, Chao Du,
  Aixin Sun, and Zhuoran Yang.
\newblock Error analyses of auto-regressive video diffusion models.
\newblock \emph{Journal of Machine Learning Research}, 27\penalty0
  (135):\penalty0 1--51, 2026.

\bibitem[Wang et~al.(2024)Wang, He, Li, Li, Yu, Ma, Li, Chen, Chen, Wang, Luo,
  Liu, Wang, Wang, and Qiao]{wang2024internvid}
Yi Wang, Yinan He, Yizhuo Li, Kunchang Li, Jiashuo Yu, Xin Ma, Xinhao Li, Guo
  Chen, Xinyuan Chen, Yaohui Wang, Ping Luo, Ziwei Liu, Yali Wang, Limin Wang,
  and Yu Qiao.
\newblock Internvid: A large-scale video-text dataset for multimodal
  understanding and generation.
\newblock In \emph{International Conference on Learning Representations}, pages
  42055--42079, 2024.

\bibitem[Wu et~al.(2026)Wu, Feng, Zhang, Qin, Li, Fan, Liu, An, Huang, Xu, and
  Yang]{echoforcing2026}
Mingqiang Wu, Weilun Feng, Zhefeng Zhang, Haotong Qin, Yuqi Li, Guoxin Fan,
  Xiaokun Liu, Zhulin An, Libo Huang, Yongjun Xu, and Chuanguang Yang.
\newblock Echo-forcing: A scene memory framework for interactive long video
  generation, 2026.

\bibitem[Xi et~al.(2026)Xi, Yang, Zhao, Li, Cai, Li, Lin, Zhang, Zhang, Li, Xu,
  Wu, Xu, Stoica, Han, and Keutzer]{quantvideogen2026}
Haocheng Xi, Shuo Yang, Yilong Zhao, Muyang Li, Han Cai, Xingyang Li, Yujun
  Lin, Zhuoyang Zhang, Jintao Zhang, Xiuyu Li, Zhiying Xu, Jun Wu, Chenfeng Xu,
  Ion Stoica, Song Han, and Kurt Keutzer.
\newblock Quant {V}ideo{G}en: Auto-regressive long video generation via 2-bit
  {KV}-cache quantization.
\newblock In \emph{Proceedings of the 43rd International Conference on Machine
  Learning}, pages 138028--138040. PMLR, 2026.

\bibitem[Xiao et~al.(2024)Xiao, Tian, Chen, Han, and Lewis]{streamingllm2024}
Guangxuan Xiao, Yuandong Tian, Beidi Chen, Song Han, and Mike Lewis.
\newblock Efficient streaming language models with attention sinks.
\newblock In \emph{International Conference on Learning Representations}, pages
  21875--21895, 2024.

\bibitem[Yang et~al.(2026)Yang, Huang, Chu, Xiao, Zhao, Wang, Li, Xie, CHEN,
  Lu, Han, and Chen]{longlive2026}
Shuai Yang, Wei Huang, Ruihang Chu, Yicheng Xiao, Yuyang Zhao, Xianbang Wang,
  Muyang Li, Enze Xie, YINGCONG CHEN, Yao Lu, Song Han, and Yukang Chen.
\newblock Longlive: Real-time interactive long video generation.
\newblock In \emph{International Conference on Learning Representations}, pages
  90037--90059, 2026.

\bibitem[Yesiltepe et~al.(2026)Yesiltepe, Meral, Akan, Oktay, and
  Yanardag]{infinityrope2026}
Hidir Yesiltepe, Tuna Meral, Adil~Kaan Akan, Kaan Oktay, and Pinar Yanardag.
\newblock Infinity-rope: Action-controllable infinite video generation emerges
  from autoregressive self-rollout.
\newblock In \emph{Proceedings of the IEEE/CVF Conference on Computer Vision
  and Pattern Recognition (CVPR)}, pages 40256--40265, 2026.

\bibitem[Yi et~al.(2026{\natexlab{a}})Yi, Jang, Cho, Nam, Yoon, and
  Kim]{deepforcing2026}
Jung Yi, Wooseok Jang, Paul~Hyunbin Cho, Jisu Nam, Heeji Yoon, and Seungryong
  Kim.
\newblock Deep forcing: Training-free long video generation with deep sink and
  participative compression.
\newblock In \emph{Proceedings of the 43rd International Conference on Machine
  Learning}, pages 148856--148886. PMLR, 2026{\natexlab{a}}.

\bibitem[Yi et~al.(2026{\natexlab{b}})Yi, Kim, Cho, Jang, Yun, and
  Kim]{worldkv2026}
Jung Yi, Minjae Kim, Paul~Hyunbin Cho, Wooseok Jang, Sangdoo Yun, and
  Seungryong Kim.
\newblock Worldkv: Efficient world memory with world retrieval and compression,
  2026{\natexlab{b}}.

\bibitem[Yin et~al.(2025)Yin, Zhang, Zhang, Freeman, Durand, Shechtman, and
  Huang]{causvid2025}
Tianwei Yin, Qiang Zhang, Richard Zhang, William~T. Freeman, Fredo Durand, Eli
  Shechtman, and Xun Huang.
\newblock From slow bidirectional to fast autoregressive video diffusion
  models.
\newblock In \emph{Proceedings of the IEEE/CVF Conference on Computer Vision
  and Pattern Recognition (CVPR)}, pages 22963--22974, 2025.

\bibitem[Zhang et~al.(2023)Zhang, Sheng, Zhou, Chen, Zheng, Cai, Song, Tian,
  R\'{e}, Barrett, Wang, and Chen]{h2o2023}
Zhenyu Zhang, Ying Sheng, Tianyi Zhou, Tianlong Chen, Lianmin Zheng, Ruisi Cai,
  Zhao Song, Yuandong Tian, Christopher R\'{e}, Clark Barrett,
  Zhangyang~"Atlas" Wang, and Beidi Chen.
\newblock H2o: Heavy-hitter oracle for efficient generative inference of large
  language models.
\newblock In \emph{Advances in Neural Information Processing Systems}, pages
  34661--34710. Curran Associates, Inc., 2023.

\bibitem[Zhang et~al.(2026)Zhang, Mao, Chang, He, Han, Tang, Wang, and
  Zhuang]{bife2025}
Zeyu Zhang, Jinyuan Mao, Shuning Chang, Yuanyu He, Yizeng Han, Jiasheng Tang,
  Fan Wang, and Bohan Zhuang.
\newblock Bife: Better interaction, fewer errors for minute-long video
  generation, 2026.

\bibitem[Zhao et~al.(2026)Zhao, Lu, Liu, Song, Deng, and
  Patras]{relaxforcing2026}
Zengqun Zhao, Yanzuo Lu, Ziquan Liu, Jifei Song, Jiankang Deng, and Ioannis
  Patras.
\newblock Relax forcing: Relaxed kv-memory for consistent long video
  generation, 2026.

\bibitem[Liao et~al.(2024)Liao, Lu, Zhang, Wan, Wang, Zhao, Zuo, Ye, and
  Wang]{devil2024}\hypertarget{suppref:devil2024}{}
Mingxiang Liao, Hannan Lu, Xinyu Zhang, Fang Wan, Tianyu Wang, Yuzhong Zhao,
  Wangmeng Zuo, Qixiang Ye, and Jingdong Wang.
\newblock Evaluation of text-to-video generation models: A dynamics
  perspective.
\newblock In \emph{Advances in Neural Information Processing Systems}, pages
  109790--109816. Curran Associates, Inc., 2024.

\bibitem[Patel et~al.(2026)Patel, Mohan, Mai, Jain, Lazebnik, and
  Li]{rigvid2026}\hypertarget{suppref:rigvid2026}{}
Shivansh Patel, Shraddhaa Mohan, Hanlin Mai, Unnat Jain, Svetlana Lazebnik, and
  Yunzhu Li.
\newblock Robotic manipulation by imitating generated videos without physical
  demonstrations.
\newblock In \emph{The Fourteenth International Conference on Learning
  Representations}, 2026.

\bibitem[Wang et~al.(2025)Wang, Liu, Chi, and Duan]{videoscene2025}\hypertarget{suppref:videoscene2025}{}
Hanyang Wang, Fangfu Liu, Jiawei Chi, and Yueqi Duan.
\newblock Videoscene: Distilling video diffusion model to generate 3d scenes in
  one step.
\newblock In \emph{Proceedings of the IEEE/CVF Conference on Computer Vision
  and Pattern Recognition (CVPR)}, pages 16475--16485, 2025.

\bibitem[Xia et~al.(2026)Xia, Xu, Liu, Wang, Li, Tang, Liu, Lan, Lu, and
  Liu]{agf2026}\hypertarget{suppref:agf2026}{}
Chenxi Xia, Yixuan Xu, Shan Liu, Jiapeng Wang, Maohua Li, Hanlin Tang, Kan Liu,
  Tao Lan, Weiyi Lu, and Xinggao Liu.
\newblock Adversarial gradient forcing for robust few-step autoregressive video
  generation, 2026.

\end{thebibliography}

\endgroup
\end{document}